\documentclass{article} 
\usepackage{iclr2027_conference,times}

\usepackage{amsmath,amsfonts,bm}

\def\eqref#1{equation~\ref{#1}}

\def\1{\bm{1}}

\DeclareMathAlphabet{\mathsfit}{\encodingdefault}{\sfdefault}{m}{sl}
\SetMathAlphabet{\mathsfit}{bold}{\encodingdefault}{\sfdefault}{bx}{n}

\usepackage[utf8]{inputenc} 
\usepackage[T1]{fontenc}    
\usepackage{url}            
\usepackage{booktabs}       
\usepackage{amsfonts}       
\usepackage{nicefrac}       
\usepackage{microtype}      
\usepackage{xcolor}         
	
\usepackage{graphicx}
\usepackage{booktabs}
\usepackage{wrapfig}
\usepackage{array}
\usepackage{multirow}
\usepackage{makecell}
\usepackage{lipsum}
\usepackage{colortbl}
\usepackage{arydshln}
\usepackage{pifont}
\usepackage{xcolor}
\usepackage{soul}   
\usepackage{enumitem}
\usepackage{tikz}
\usepackage{listings}

\lstdefinestyle{paperprompt}{
    basicstyle=\ttfamily\footnotesize,
    columns=fullflexible,
    keepspaces=true,
    breaklines=true,
    breakatwhitespace=true,
    showstringspaces=false,
    numbers=none,
    frame=single,
    framerule=0.4pt,
    rulecolor=\color{black!30},
    backgroundcolor=\color{black!3},
    framesep=6pt,
    xleftmargin=7pt,
    xrightmargin=7pt,
    aboveskip=0pt,
    belowskip=0pt
}

\usepackage{float}

\definecolor{lightred}{RGB}{255,200,200}
\definecolor{lightgreen}{RGB}{200,255,200}
\definecolor{lightblue}{RGB}{200,200,255}
\definecolor{lightpurple}{RGB}{235,225,255}
\newcommand{\hly}[1]{{\sethlcolor{yellow!65}\hl{#1}}}

\usepackage{xcolor}
\usepackage{soul}
\sethlcolor{yellow} 

\definecolor{NS}{HTML}{FDC9C9} 
\definecolor{RS}{HTML}{C7EDFE} 
\definecolor{IE}{HTML}{B7E2B9} 
\definecolor{AN}{HTML}{E5BDF5} 

\definecolor{Gray}{gray}{0.85}
\definecolor{darkgreen}{rgb}{0.0, 0.5, 0.0} 
\definecolor{LightCyan}{rgb}{0.88,1,1}
\definecolor{LGray}{gray}{0.95}
\definecolor{lightred}{RGB}{255, 220, 220} 
\definecolor{mypurple}{RGB}{180,132,216}
\definecolor{eccvblue}{rgb}{0.12,0.40,0.85}
\definecolor{refbrown}{RGB}{230, 0, 0}
\usepackage[
    pagebackref,
    breaklinks,
    colorlinks,
    citecolor=eccvblue,
    linkcolor=refbrown,
    urlcolor=eccvblue
]{hyperref}
\newcommand{\hlg}[1]{{\sethlcolor{gray!20}\hl{#1}}}
\definecolor{peach}{HTML}{FFD3B0}
\colorlet{peach55}{peach!55!white}

\definecolor{purcolor}{RGB}{209,188,224}

\definecolor{purcolor}{RGB}{209,188,224}

\newcommand{\purhl}[1]{%
  {\sethlcolor{purcolor!75}\hl{#1}}%
}

\sethlcolor{peach55}
\newcommand{\peachhl}[1]{%
  {\sethlcolor{peach55}\hl{#1}}%
}
\usepackage{dashrule}

\usepackage{subcaption}
\usepackage{amsmath}
\usepackage{xcolor}
\usepackage{algorithm}
\usepackage{algpseudocode}
\usepackage{wrapfig}
\usepackage{caption} 
\algrenewcommand\algorithmicrequire{\textbf{Input:}}
\algrenewcommand\algorithmicensure{\textbf{Output:}}

\title{\vspace{-0.85cm}Your Large Vision-Language Model Already Knows How to Localize Changes}

\author{
Jae-Woo Kim\textsuperscript{1},
Hyeongbeom Kim, and
Ue-Hwan Kim\textsuperscript{1}\thanks{ Corresponding author.}
\\
\textsuperscript{1}Gwangju Institute of Science and Technology,
Gwangju, Republic of Korea
}

\iclrfinalcopy

\begin{document}

\maketitle

\begin{abstract}
Visual change understanding necessitates both \textit{seeing} and \textit{saying}. However, existing approaches typically realize only one of these capabilities: LVLMs excel at \textit{saying} changes but struggle to precisely \textit{see} them, whereas localization-only methods can accurately \textit{see} changes but lack the semantic capacity to \textit{say} what those changes represent. To fill this gap, we endow LVLMs with the ability to reliably \textit{see} changes. By investigating the attention head representations in frozen LVLMs, we find that a small subset of attention heads ($\leq$$0.7\%$ of all attention heads) already encodes change-informative spatial evidence. We excavate these heads by measuring their attention sum deviation from an unchanged self-reference baseline and their spatial consistency across both image directions. Despite being selected without pixel-level supervision, these heads produce responses that closely align with the ground truth. Furthermore, we diffuse their attention through semantic affinities extracted from the frozen vision encoder---rendering stable maps for effective SAM refinements. Extensive experiments across diverse change localization benchmarks demonstrate that our training-free framework substantially surpasses LVLM-based baselines and matches dedicated localization-only approaches. Our results suggest that LVLMs encode an innate spatial understanding of changes via distinct attention patterns, which, combined with their world knowledge and strong descriptive capabilities, enables comprehensive and generalizable change understanding.

\end{abstract}

\begin{figure}[H]
    \centering
    \vspace{-0.45cm}
    \includegraphics[width=\linewidth]{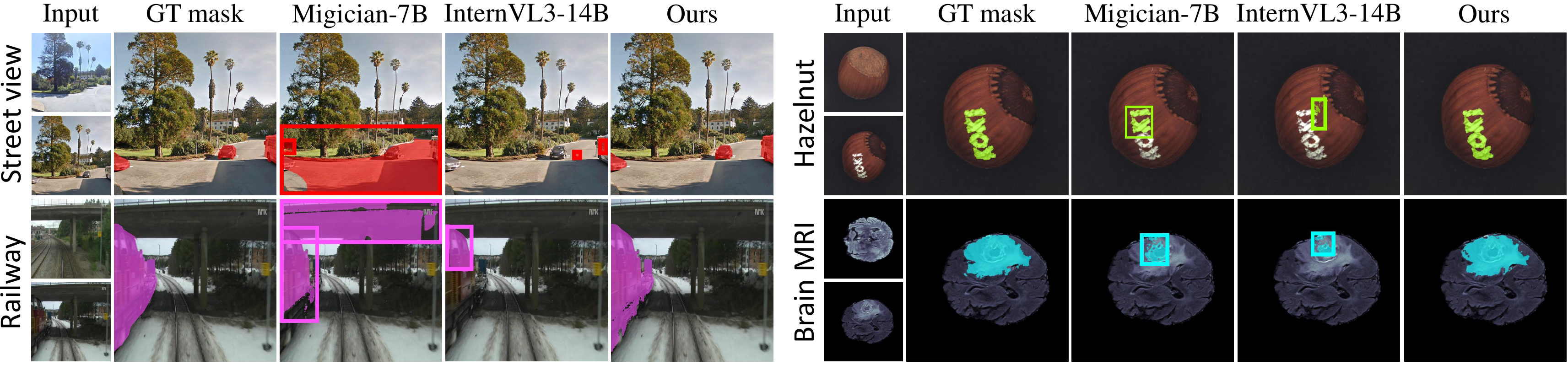}
    \vspace{-0.5cm}
    \caption{\textbf{Change localization results.} Existing LVLMs with bounding-box-guided SAM struggle to localize changes, whereas ours---built on InternVL3-14B---accurately identifies the changed regions.}
\label{fig:intro_teaser}
\end{figure} 

\vspace{-0.4cm}
\section{Introduction}
\label{sec:introduction}

Humans effortlessly understand visual discrepancies \citep{Gleitman2007OnTG, Hollingworth2007ObjectpositionBI}: they concurrently identify where a change occurred, articulate what has changed, and express its context and significance in natural language \citep{Park2019RobustCC, Zou2022SPottheDifferenceSP}. This seamless integration of perceptual recognition and linguistic reasoning transforms low-level visual differences into actionable understanding---enabling adaptive decision-making in ever-evolving environments \citep{Kim2026MA3DSGM3, Yoon2026VSCDVS}. Replicating this capability to naturally  \textit{see} and \textit{say} changes therefore has long been a central goal for AI, with applications spanning incident monitoring, autonomous driving, anomaly inspection, media forensics, and medical diagnosis \citep{Sakurada2018WeaklySS, Bergmann2019MVTecA, Baid2021TheRB, Wang2022HowTR, Tu2024DistractorsImmuneRL, Liu2024ChangeAgentTI, Kim2024TowardsGS}.

The recent emergence of Large Vision-Language Models (LVLMs) offers a compelling path toward this goal \citep{Yang2025Qwen3TR, Zhu2025InternVL3EA, An2026LLaVAOneVision2TN}. By jointly processing image pairs and reasoning over their relationships, modern LVLMs demonstrate a remarkable ability to describe complex changes across diverse scenarios \citep{Wang2024MuirBenchAC, Xu2024MCBenchAB, Kim2026C3BenchAC}. However, as illustrated in Figure \ref{fig:intro_teaser}, their ability to \textit{say} changes does not translate into precise \textit{seeing}. When asked to localize changes, LVLMs often produce inaccurate bounding boxes---resulting in poor masks even after SAM refinement. This reveals a fundamental output gap: LVLMs can articulate what has changed but cannot reliably externalize the corresponding spatial evidence through coordinate generation. Conversely, localization-only methods built upon vision foundation models \citep{Kirillov2023SegmentA, Oquab2023DINOv2LR, Lin2024RobustSC, Kim2024TowardsGS} can accurately delineate changed regions but cannot explain what those changes mean; precise localization and semantic description remain disconnected. This asymmetry raises our central question: How can we unlock the spatial knowledge underlying what LVLMs already know how to \textit{say}, enabling them to reliably \textit{see} changes?

One possible alternative is to fine-tune LVLMs with grounding supervision; however, extending this paradigm to change localization requires costly bitemporal annotations \citep{Zheng2021ChangeIE, Kim2024TowardsGS}---constraining the scale and diversity of supervision required for broad generalization. Thus, to overcome this limitation, we design two key innovations: \textit{attention head filtering criteria} and \textit{semantic-guided attention diffusion}. By investigating the attention head representation of the frozen LVLMs, we discover that change-informative spatial evidence is already encoded in a small subset of attention heads. We identify these heads using two principled criteria: \textit{Attention Sum Deviation} selects heads whose bidirectional responses deviate strongly from a semantically unchanged self-reference, while \textit{Attention Spatial Consistency} retains heads that localize the same changed regions under input-order reversal. Surprisingly, despite being selected without pixel-level supervision, these heads produce spatial responses that consistently align with the ground-truth change masks. We then propagate their peak-dominated responses through semantic affinities from the frozen vision encoder---producing coherent maps for effective SAM refinement. Finally, as described in Figure \ref{fig:intro_teaser}, our method endows LVLMs with the ability to \textit{see} changes---all without annotation-intensive training data---by unlocking the full potential inherited in their hidden visuospatial representation.

We validate our framework across ten LVLMs spanning diverse parameter scales, architectures, and training corpora, as well as across a broad range of change recognition benchmarks---encompassing urban and suburban environments, rural railway scenes, manufactured products, and brain MRI. Our framework outperforms the existing LVLM-based methods by significant margins. Furthermore, our method performs comparably to dedicated localization-only methods that leverage vision foundation models. These results show that modern LVLMs can effectively serve as change localizers, intrinsically encoding their understanding of changes as a spatially meaningful pattern within their attention maps. To the best of our knowledge, this is the first effort to reveal this capability and amplify it into a solid framework for comprehensive and generalizable change understanding. 

To summarize, we highlight the main contributions of this paper below:
\begin{itemize}[
    leftmargin=1em,
    labelsep=0.4em,
    noitemsep,
    topsep=0pt
]
    \item We identify that change localization signals are already encoded in a sparse set of LVLM's attention heads and present two principled criteria for systematically selecting them.

    \item We design a simple training-free framework that leverages selected attention heads and the LVLM's vision encoder---enabling LVLMs to \textit{see} changes.

    \item We evaluate our method across a diverse set of LVLMs. Our framework significantly outperforms previous LVLM-based approaches and even matches dedicated localization-only methods.

\end{itemize}

\section{Related Work}
\label{sec:related_work}
We discuss the most relevant literature here and provide more scope and discussion in Appendix \ref{sup:e}.

Visual change understanding has progressed through two complementary fields: change captioning, which describes what has changed in natural language \citep{Park2019RobustCC, Forbes2019NeuralNG, Shi2020FindingIA}; and change localization, which identifies where changes occurred in pixel-wise change masks \citep{Alcantarilla2016StreetviewCD, Sakurada2017DenseOF}---the focus of this study. While change captioning has traditionally relied on specialized architectures and paired-image annotations, the advance of LVLMs has substantially reshaped this landscape. Building upon large-scale vision-language pretraining and increasingly capable multi-image reasoning \citep{Xu2024MCBenchAB, Wang2024MuirBenchAC, Meng2024MMIUMM}, LVLMs now leverage their broad world knowledge to directly compare image pairs and describe their differences without task-specific training \citep{Tu2023ViewpointAdaptiveRD, Tu2024DistractorsImmuneRL}. As demonstrated in \textsc{C3-Bench} \citep{Kim2026C3BenchAC}, modern LVLMs substantially outperform conventional change captioning models across a broad spectrum of real-world change contexts---marking a remarkable leap in open-domain change understanding. Therefore, the primary bottleneck is no longer verbalizing the semantics of changes, but whether this understanding can be reified visually. Accordingly, this paper focuses on change localization as the missing piece towards more comprehensive change understanding.

Early change localization methods primarily used CNNs to learn pairwise representations \citep{Alcantarilla2016StreetviewCD,Wang2022HowTR}. With the emergence of vision foundation models, this paradigm has shifted toward leveraging robust pretrained features rather than learning representations from scratch. Methods based on SAM and DINOv2 accomplish this by introducing lightweight adapters \citep{Li2025SAMBasedBC} or task-specific decoders for change mask prediction \citep{Lin2024RobustSC}. This direction has also enabled training-free approaches---such as GeSCF \citep{Kim2024TowardsGS}---which repurpose SAM’s latent features for zero-shot change localization. However, despite their robustness, these approaches can only delineate where changes occurred, not explain what those changes mean in natural language.

Complementing these vision-only approaches, modern LVLM-based localization methods provide a strong baseline for change localization. Several studies have explored localization in single-image settings \citep{Rasheed2023GLaMMPG}, where models localize a text-specified target through coordinate generation \citep{Ren2024GroundedSA}, specialized \texttt{[seg]} tokens \citep{Lai2023LISARS}, or internal attention signals \citep{Wu2024FLMMGF, Kang2025YourLV}. More recently, their capability has been extended to multi-image grounding; for example, Migician performs free-form grounding across multiple images through a dedicated multi-image grounding dataset \citep{Li2025MigicianRT}. However, these approaches assume that the localization target is readily identifiable from the given instruction (e.g., ``\textit{where did I park the car from Image 1 in Image 2?}''). Our change localization poses a distinct challenge: As established by \citep{Kim2026C3BenchAC}, trustworthy change reasoning requires LVLMs to jointly compare \textit{two images} under a \textit{prompt} that defines which differences constitute meaningful changes and which should be dismissed as pseudo-changes---the localization target is not given a priori. Therefore, reliable change localization must also be grounded in the same context-conditioned reasoning---a setting that remains difficult to address with existing LVLM-based localization methods (see results in Section \ref{sec:ex_and_re}).

\vspace{-1.9pt}
\section{Preliminaries}
\label{sec:methodology}

Since our method employs LVLMs' internal representation, we first recap their relevant architecture.

\textbf{Terminology.} LVLMs typically consist of a vision encoder, a modality projector, and a large language model \citep{Liu2023VisualIT}. Given an input image pair $(I_a,I_b)$, the vision encoder $\mathcal{E}_v$ first independently extracts their visual token sequences $F_a$$=$$\mathcal{E}_v(I_a)$ and $F_b$$=$$\mathcal{E}_v(I_b)$, where $F_a,F_b\in\mathbb{R}^{P^2\times d_v}$, $P^2$ denotes the number of visual patch tokens, and $d_v$ is the visual feature dimension. The projector $\mathcal{P}$ then maps the visual tokens into the language embedding space, yielding $Z_a^v$$=$$\mathcal{P}(F_a)$ and $Z_b^v$$=$$\mathcal{P}(F_b)$, while the text embedding layer $\mathcal{E}_t$ encodes the prompt $T$ as $Z^t$$=$$\mathcal{E}_t(T)$. Here, $Z_a^v,Z_b^v\in\mathbb{R}^{P^2\times d_t}$ and $Z^t\in\mathbb{R}^{L\times d_t}$, where $d_t$ denotes the language embedding dimension and $L$ is the number of text tokens. Finally, the visual and textual embeddings are concatenated as $Z^0$$=$$[Z_a^v;Z_b^v;Z^t]\in\mathbb{R}^{(2P^2+L)\times d_t}$ to form the input sequence to the language model. 


\textbf{Multi-Head Self Attention.} The input embeddings $Z^0$ are passed through a sequence of decoder blocks, each containing multi-head self attention and a feed-forward network \citep{Vaswani2017AttentionIA}. We focus on the self-attention heads, as they operate at the finest granularity for token-level interactions. At layer 
$\ell$ and head $h$, the hidden state from the previous layer $Z^{\ell-1}$ is projected into query $\mathit{Q}$, key $\mathit{K}$, and value $\mathit{V}$ $\in\mathbb{R}^{(2P^2+L)\times d_h}$ matrices, where $d_h$ is the hidden dimension of the attention head. Then, the attention head computes the attention weights as:
\begin{equation}
\mathbf{A}^{\ell,h}(Z^{\ell-1})
= \text{Softmax}(QK^T/ \sqrt{d_h}) \in\mathbb{R}^{(2P^2+L)\times (2P^2+L)}.
\end{equation}
Here, attention weights quantify the similarity between the query $Q$ and key $K$ matrices.


\textbf{Text-to-Image Attention Maps}. Given the autoregressive nature of large language models, information accumulates from preceding tokens to subsequent ones---causing the final token to encapsulate the semantics of the entire sentence \citep{Kang2025YourLV, Kim2025InterpretingAH}. Therefore, to \textit{reify where an LVLM focuses on} under a given instruction, we examine how the query embedding of the final prompt token $q_t$ attends to the visual tokens of each input image. Specifically, we define the attention weight vector as:
\begin{equation}
\mathbf{a}^{\ell,h}
= \text{Softmax}(q_tK^T/ \sqrt{d_h}) \in\mathbb{R}^{1\times (2P^2+L)}.
\end{equation}
We then extract the visual token segments $\mathbf{a}^{\ell,h}\bigl[:,0:P^2\bigr]$ and $\mathbf{a}^{\ell,h}\bigl[:,P^2:2P^2\bigr]$, which correspond to the text-to-image attention maps for the first and second images---denoting them as $\mathbf{a}_{\text{1st}}^{\ell,h}$ and $\mathbf{a}_{\text{2nd}}^{\ell,h}$. Importantly, these maps are defined \textit{positionally}: for $(I_a,I_b)$, they correspond to $I_a$ and $I_b$, whereas swapping the input image order to $(I_b,I_a)$ reverses the correspondence.

\section{Methodology}
\label{sec:experiments}

As demonstrated in prior studies \citep{Voita2019AnalyzingMS, Clark2019WhatDB, Raghu2021DoVT, Walmer2022TeachingMI, Li2023InterpretingAE, Gould2023SuccessorHR, Kumar2023SharedFS, Cabannes2024IterationHA, Zheng2024AttentionHO, Bi2024UnveilingVP, Kang2025YourLV, Rawlekar2026FindingDO}, attention heads exhibit distinct functional specializations. Here, our objective is to discover change-informative attention heads and translate their spatial signals into final change masks. 

For the following analyses, we randomly sample 1,000 image pairs from the VL-CMU-CD training set \citep{Alcantarilla2016StreetviewCD} and investigate LVLMs' text-to-image maps. This choice offers two key advantages: \textit{(i)} As changed instances in VL-CMU-CD are in only one image ($I_a$) within each pair, it isolates attention head responses without confounding potential effects from simultaneous changes in both images; and \textit{(ii)} Severe illumination, weather, and seasonal differences introduce challenging pseudo-changes, retaining attention heads that respond to meaningful changes rather than superficial appearance shifts. Despite being investigated under this one-sided setting, our method generalizes to diverse settings where changes may occur in both images---such as ChangeVPR \citep{Kim2024TowardsGS}. Appendix~\ref{sup:dataset} further confirms robust performance across head-analysis datasets.

\subsection{Attention Head Filtering Criteria}
\label{sec4.1}
Inspired by prior studies \citep{Kang2025YourLV, Kim2024TowardsGS}, we posit that effective localization requires \textit{change-responsive} and \textit{order-consistent} attention heads. For this, we present two key criteria.

\begin{figure}[t]
    \centering
    \vspace{-0.3cm}
    \includegraphics[width=\linewidth]{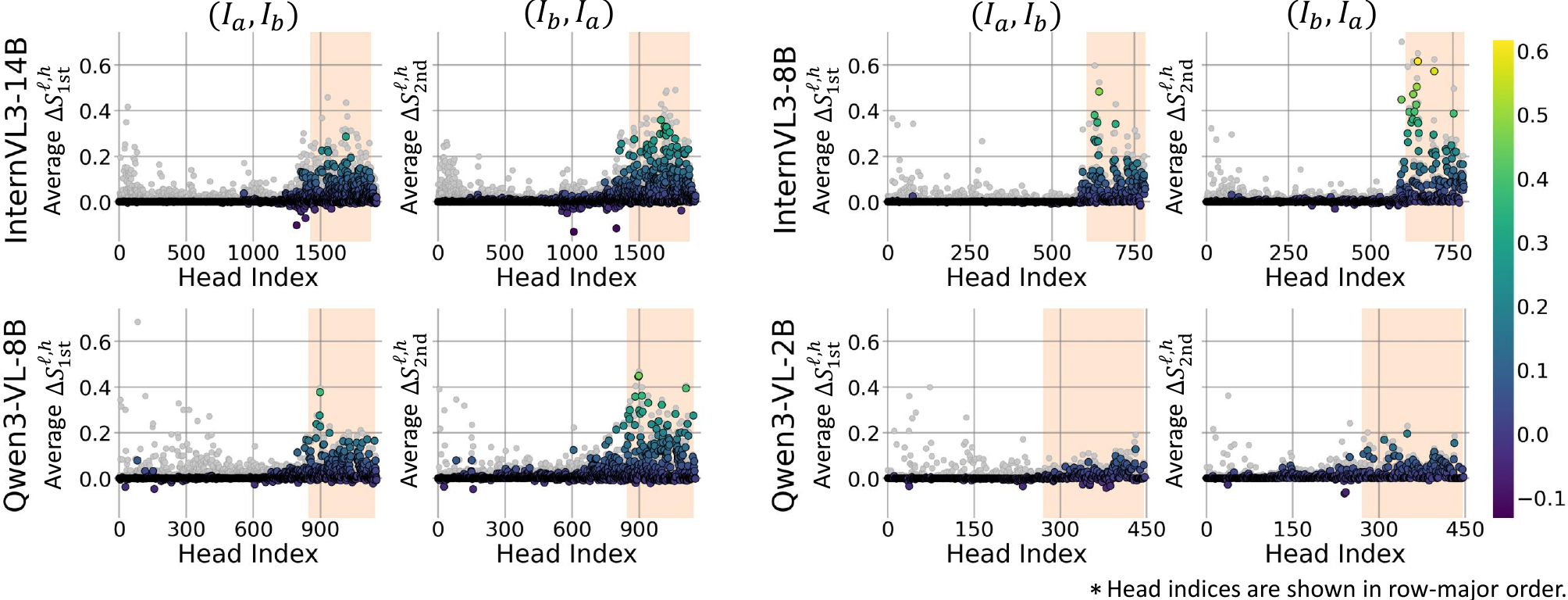}
    \vspace{-0.6cm}
    \caption{\textbf{Average $\Delta S_{1st}^{\ell,h}$ and $\Delta S_{2nd}^{\ell,h}$ values for each attention head}. Across different LVLMs, attention heads exhibit similar patterns, with the heads at \peachhl{middle-to-late} layers consistently showing strong responses. The \hlg{gray} points denote heads that were highly activated before the subtraction.}
    \vspace{-0.2cm}
    \label{fig4}
\end{figure}

\textbf{Criterion 1: Attention Sum Deviation.} In general, attention sum directly measures how strongly a head responds to each image in the changed input pair $(I_a,I_b)$. However, a high activation does not necessarily indicate strong change responsiveness. This is because attention values may also be driven by salient objects, distinctive textures, or other image-specific artifacts unrelated to the change \citep{Simoni2021LocalizingOW, Wang2022SelfSupervisedTF, Rawlekar2026FindingDO}. To address this issue, we measure the \textit{deviation} from a self-augmented, unchanged baseline $(I_a,\hat{I_a})$ rather than investigating the changed pair alone. Specifically, we build $\hat{I}_a$ by applying pseudo-change transformations \citep{Ramkumar2021SelfSupervisedPF}---such as photometric perturbations---to the change-containing image $I_a$. We then subtract the resulting baseline attention map element-wise from that of $(I_a,I_b)$ and sum the residual responses to obtain $\Delta S_{\mathrm{1st}}^{\ell,h}$$=$$\sum_{i=1}^{P^2}(\mathbf{a}^{\ell,h}_\mathrm{1st}[i]-\hat{\mathbf{a}}_\mathrm{1st}^{\ell,h}[i])$. Applying the same procedure under the reversed input order $(I_b,I_a)$ yields $\Delta S_{\mathrm{2nd}}^{\ell,h}$. Figure \ref{fig4} visualizes these deviations averaged over 1,000 samples. Surprisingly, strong deviations concentrate in a sparse subset of \peachhl{middle-to-late} layer heads, while early-layer activations are largely suppressed through baseline subtraction. Based on this insight, we consider heads with large deviations under both input directions highly responsive to visual changes.

\begin{figure}[t]
    \centering
    \vspace{-0.6cm}
    \includegraphics[width=0.92\linewidth]{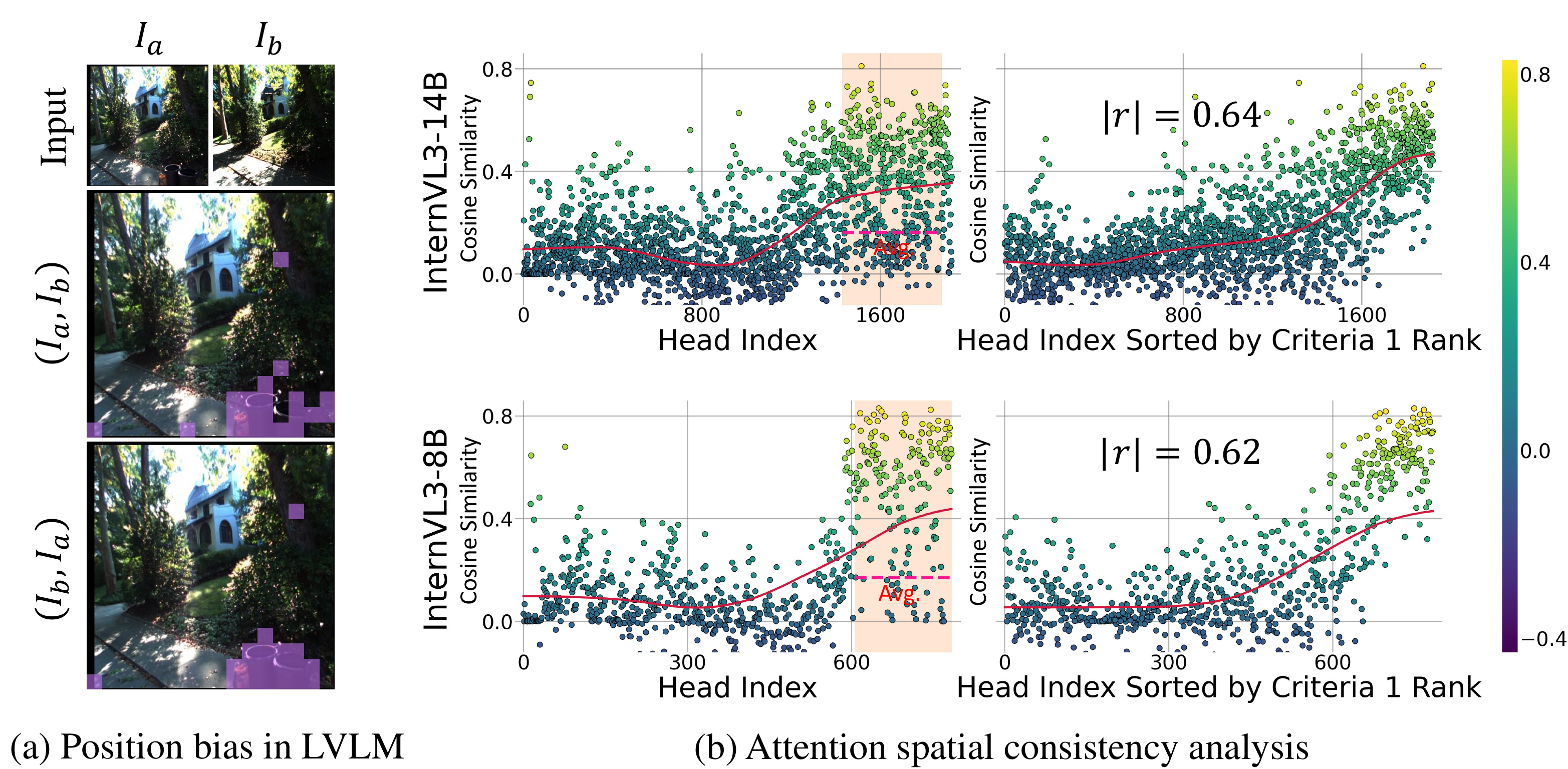}
    \vspace{-0.2cm}
    \caption{\textbf{(a) Position bias in LVLM}. When the input order is reversed, the LVLM’s attention focus shifts even though it refers to the same changed instances. \textbf{(b) Attention spatial consistency analysis}. As heads rank higher under criterion 1, spatial consistency increases, with a Pearson correlation $|r|$$>$$0.6$. Moreover, the corresponding heads exhibit cosine similarities far above the overall average.}
    \label{fig5}
    \vspace{-0.2cm}
\end{figure}

\textbf{Criterion 2: Attention Spatial Consistency.} While criterion 1 coarsely excavates heads that activate strongly under both input orders, it does not guarantee that these responses correspond to the same spatial regions. As depicted in Figure \ref{fig5}(a), position biases \citep{Wu2024VisualHA, Tian2025IdentifyingAM, Kim2026C3BenchAC} may cause a head to respond differently depending on whether the changed instance appears first or second in the input sequence. Reliable change localization, therefore, requires heads that remain robust to such biases. We therefore examine the cosine similarity between the patch-level deviation maps $(\mathbf{a}_{\mathrm{1st}}^{\ell,h}-\hat{\mathbf{a}}_{\mathrm{1st}}^{\ell,h}\bigr)$ and $(\mathbf{a}_{\mathrm{2nd}}^{\ell,h}-\hat{\mathbf{a}}_{\mathrm{2nd}}^{\ell,h}\bigr)$---both pointing to the changed instance in $I_a$---and retain the top-$k$ heads whose similarity exceeds $\tau$, preserving only those change-responsive heads that consistently localize the same changed regions. Interestingly, as illustrated in Figure \ref{fig5}(b), the rank of attention sum deviation and spatial consistency exhibit a strong Pearson correlation ($|r|$$>$$0.6$). Moreover, layers with heads highly ranked by criterion 1 exhibit cosine similarities well above the overall average. These findings highlight that both criteria provide complementary yet closely related signals, enabling us to identify change-responsive heads with reliable spatial consistency.


\begin{figure}[t]
    \centering
    \includegraphics[width=\linewidth]{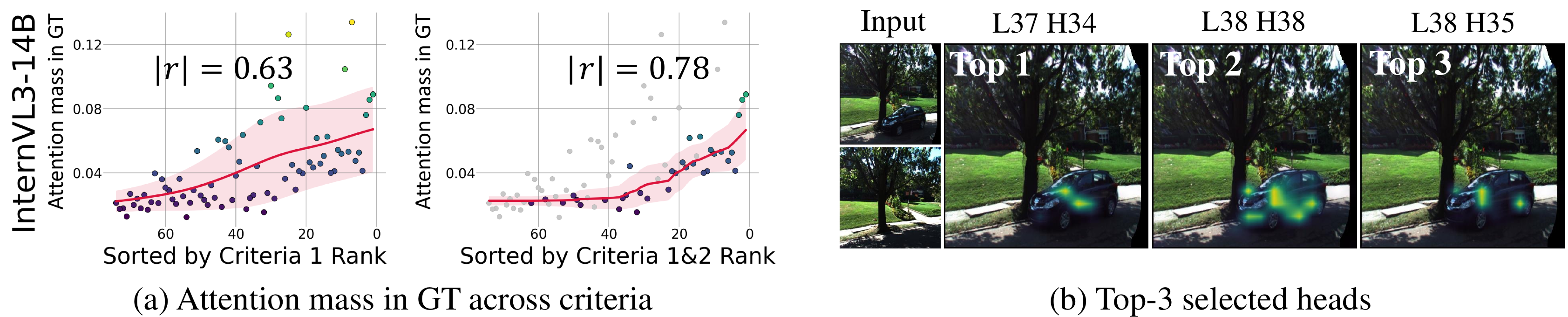}
    \vspace{-0.6cm}
    \caption{\textbf{(a) Attention mass in GT across criteria}. We report the average $\Delta_{\mathrm{GT}} S^{\ell,h}$ for bidirectional deviation maps (1st and 2nd). The \hlg{gray} points indicate filtered heads. \textbf{(b) Top-3 selected heads}. Here, L37 H34 refers to the 34th attention head in the 37th layer of the LVLM \citep{Kang2025YourLV}.}
    \label{fig6}
\end{figure}

\subsection{Identifying Change-Informative Heads via Two Criteria}
\label{sec4.2}
First, we rank all heads independently according to the average $\Delta S_{1st}^{\ell,h}$ and $\Delta S_{2nd}^{\ell,h}$,  retaining the top 100 heads from each ordering. We then take their intersection to identify heads that respond strongly under both directions (criterion 1). For InternVL3-14B \citep{Zhu2025InternVL3EA}, this results in 74 heads, approximately 4\% of total attention heads. Applying a cosine similarity threshold $\tau$ of $0.5$ further reduces this set to 33 heads, from which we select the top-$k$ heads with the highest spatial consistency (criterion 2). Figure \ref{fig6}(a) shows that the two criteria effectively identify heads responsive to actual changes. The Pearson correlation between the criterion-induced rank and GT attention mass $\Delta_{\mathrm{GT}} S^{\ell,h}$ increases from $0.63$ after criterion 1 to $0.78$ after criterion 2---indicating strong correlations. Similar trends are also observed in other LVLMs in Appendix \ref{sup:c2}, demonstrating their generality. This result indicates that our criteria not only select heads that are responsive and spatially consistent, but also favor heads that focus on the actual changed regions, aligned with the GT change mask. 

Meanwhile, as illustrated in Figure \ref{fig6}(b), the selected heads exhibit two key characteristics: (\textit{i}) They attend to a shared core of the changed instance, while each attention head covers slightly different surrounding regions---suggesting that aggregating multiple heads can be beneficial; (\textit{ii}) Their attention is highly peak-dominated, causing direct binarization to capture only fragmented changes---motivating \textit{semantic-guided attention diffusion} to propagate sparse responses across coherent changed regions.

\vspace{-0.1cm}
\subsection{Semantic-guided Attention Diffusion (SAD)}
\label{sec4.3}

\begin{wrapfigure}{r}{0.52\textwidth}
\vspace{-1.2em}
\centering
\begin{minipage}{0.50\textwidth}
\color{black}

\hrule height 0.5pt
\vspace{0.35em}

\refstepcounter{algorithm}
\label{alg:sad}
\noindent{\fontsize{8pt}{9pt}\selectfont
\textbf{Algorithm~\thealgorithm: Semantic-guided Attention Diffusion (SAD)}}

\vspace{0.15em}
\hrule height 0.5pt
\vspace{0.15em}

\scriptsize
\begin{algorithmic}[1]
\Require Peak attention $\mathbf{y}$, visual features $\mathit{F}$,
$n$, and $\alpha$
\Ensure Refined attention
$\mathbf{y}_{\mathrm{sol}}=\lim_{T\to\infty}\mathbf{y}^{(T)}$

\State $\widehat{\mathit{F}}_i
\gets \mathit{F}_i/\lVert\mathit{F}_i\rVert_2$

\State $\mathbf{S}
\gets \widehat{\mathit{F}}\widehat{\mathit{F}}^\top$

\State $\mathbf{A}
\gets \operatorname{TopN}(\mathbf{S},n)$

\State $\mathbf{W}
\gets \operatorname{RowNorm}
\bigl(\max(\mathbf{A},\mathbf{A}^{\top})\bigr)$

\State $\mathbf{y}^{(0)}\gets\mathbf{y}$

\For{$t=0,\ldots,T-1$} \Comment{Conceptual recurrence}
    \State $\mathbf{y}^{(t+1)}
    \gets \alpha\mathbf{W}\mathbf{y}^{(t)}
    +(1-\alpha)\mathbf{y}$
\EndFor

\State \Return
$\mathbf{y}_{\text{sol}}$$=$$\lim_{T\to\infty}\mathbf{y}^{(T)}$$=$$(1-\alpha)(\mathbf{I}-\alpha\mathbf{W})^{-1}\mathbf{y}$
\end{algorithmic}

\vspace{0.25em}
\hrule height 0.5pt
\end{minipage}
\vspace{-1.0em}
\end{wrapfigure}

Motivated by the personalized PageRank algorithm \citep{Page1999ThePC}, we
employ semantic affinities derived from the LVLM's frozen vision encoder (ViT) to diffuse attention values---in a self-contained manner---as ViTs tend to capture semantic relationships across patches \citep{Caron2021EmergingPI}. First, we construct a semantic affinity graph $\mathbf{S}$ with normalized ViT features (lines 1--2). We then retain the top-$n$ neighbors per patch (line 3), symmetrize it, and convert it into a diffusion matrix $\mathbf{W}$ (line 4). This matrix controls attention diffusion to semantic neighbors---propagating higher attention values to more similar patches. Finally, peak-dominated attention $\mathbf{y}$ is diffused to its convergence---yielding the stabilized map $\mathbf{y}_{\text{sol}}$ (lines 5--9); here, we use direct linear solve without iterative updates.


\vspace{-0.1cm}
\subsection{Localizing Changes with Your Large Vision-Language Model}
\label{sec4.4}

\begin{wrapfigure}{r}{0.6\textwidth}
    \vspace{-0.35cm}
    \centering
    \includegraphics[width=\linewidth]{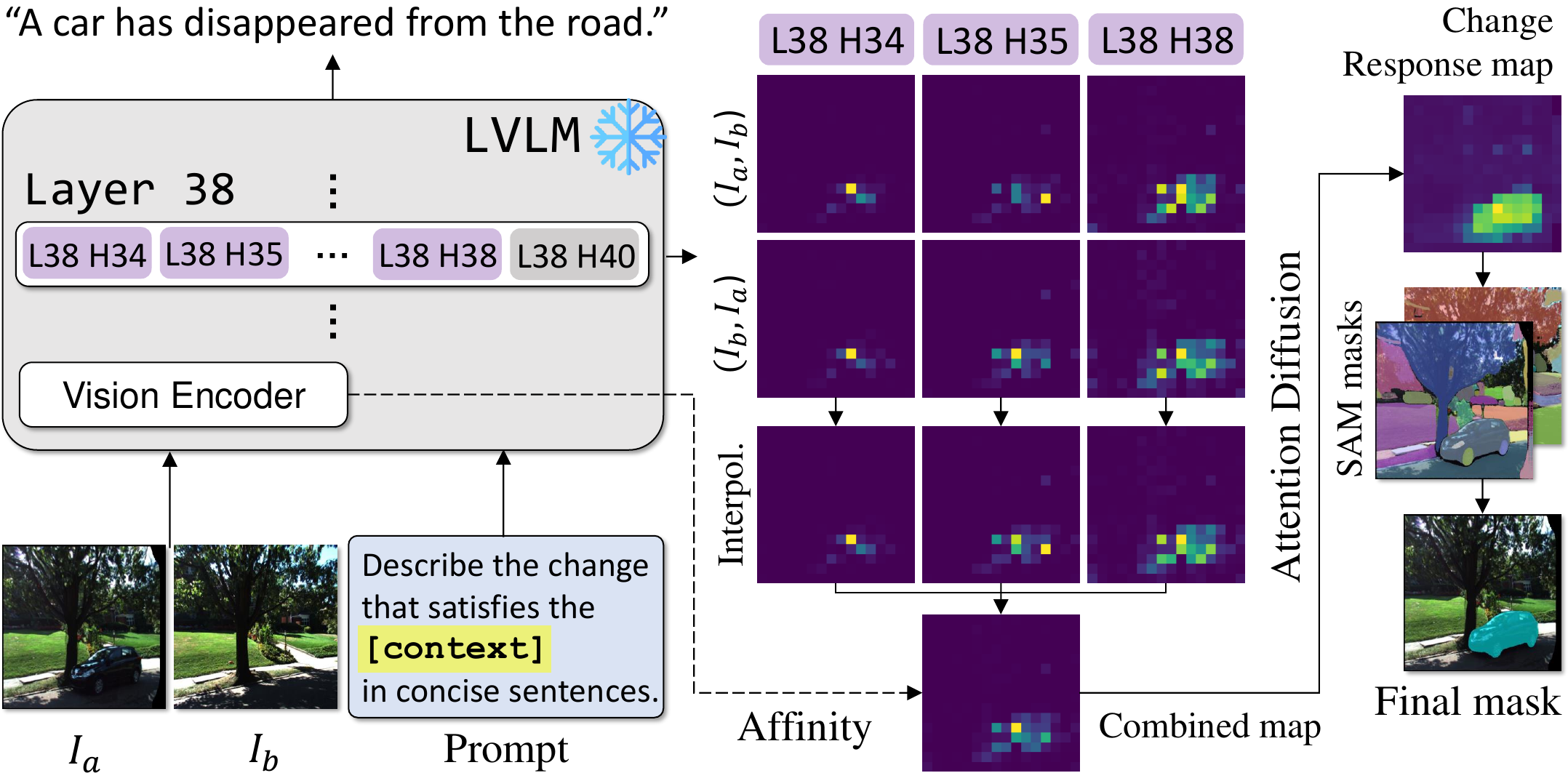}
    \vspace{-0.5cm}
    \caption{\textbf{Our training-free change localization method.} Here, {\fontsize{7.5pt}{9pt}\selectfont\hly{\texttt{\textbf{[context]}}}} can be modified to adapt to different change scenarios. See Appendix~\ref{sup:b3} for the full {\fontsize{7.5pt}{9pt}\selectfont\hly{\texttt{\textbf{[context]}}}} prompts.} 
    \label{fig7:framework}
    \vspace{-0.4cm}
\end{wrapfigure}

In the previous subsection, we showed that our two criteria adequately find change-informative heads and presented a straightforward algorithm to stabilize them. Based on this insight, we design a training-free framework for localizing changes (see Figure \ref{fig7:framework}). Specifically, following the procedure in Section \ref{sec4.2}, we select the top-$k$ heads that satisfy both criteria. Next, the image pair and text prompt are fed into the LVLM, and bidirectional deviation maps are extracted from the selected heads. The resulting maps are interpolated and assembled via element-wise summation to form the combined map, which is then stabilized using the SAD algorithm (Section \ref{sec4.3}) to produce the change response map. Finally, we binarize the obtained change response map using its mean value and select sufficiently overlapping SAM or MedSAM \citep{Ma2025MedSAM2SA} mask proposals---following the paradigm in GeSCF \citep{Kim2024TowardsGS}---as the final change mask. Note that our framework can readily adapt to diverse change scenarios by exploring the LVLM’s knowledge through simple prompt modification ({\fontsize{7.5pt}{9pt}\selectfont\hly{\texttt{\textbf{[context]}}}}). Here,  {\fontsize{7.5pt}{9pt}\selectfont\hly{\texttt{\textbf{[context]}}}} specifies the relevant changes to detect and the irrelevant differences to ignore for each change scenario \citep{Kim2026C3BenchAC}. Further details---including full equations, hyperparameters, and prompts---are offered in Appendix \ref{sup:b}.




\section{Experiments and Results}
\label{sec:ex_and_re}


\subsection{Experimental Setup}

\textbf{Benchmarks}. We evaluate the effectiveness of our framework based on two localization benchmarks: \textit{(i)} We adopt the \textit{GeSCD benchmark} of \citep{Kim2024TowardsGS}, which evaluates the generalizability of change localization algorithms on the ChangeVPR dataset. The dataset comprises three challenging splits---SF-XL, St Lucia, and Nordland---spanning urban, suburban, and rural railway scenes under substantial appearance shifts; \textit{(ii)} We further evaluate on the \textit{zero-shot anomaly detection benchmark}---using MVTecAD \citep{Bergmann2019MVTecA} and Brain AD \citep{Baid2021TheRB}---to localize anomalies in industrial inspection and brain MRI. Following \citep{Gao2025MetaUASUA}, we formulate anomaly detection as a paired-image setting by matching each query image with a normal reference. We measure F1-Score as our primary metric. Additional details of our benchmark settings are provided in Appendix \ref{sup:a1}.

\textbf{Models}. We validate our approach on ten frozen LVLMs to demonstrate its broad applicability. Our main experiments include:
Qwen-2-VL \citep{Yang2024Qwen2TR}, LLaVA-OneVision families \citep{Li2024LLaVANeXTInterleaveTM, Li2024LLaVAOneVisionEV, An2025LLaVAOneVision15FO, An2026LLaVAOneVision2TN}, Qwen-3-VL-Instruct \citep{Yang2025Qwen3TR}, and InternVL3 \citep{Zhu2025InternVL3EA}, with model parameters spanning from 2B to 14B. These models natively support multi-image inputs. To broaden our evaluation, we additionally include LLaVA-1.5-7B \citep{Liu2023VisualIT}, which is originally designed for single-image inputs. Following prior works \citep{Nguyen2024CalicoPS, Xu2024MCBenchAB}, we extend it to process multiple images and apply the same protocol described in Section \ref{sec4.4}. We select and \textit{fix} the top-$k$ heads from the VL-CMU-CD training set, with $k$$=$$3$ for all LVLMs.

\textbf{Baselines}. To position our method within the broader landscape of change localization, we compare our method against a diverse set of approaches capable of localizing changes: \textit{(i)} \textit{Previous localization-only methods}, which are explicitly designed to predict pixel-wise change masks \citep{Chen2021DRTANetDR, Wang2022HowTR, Chen2023CLIPADAL, Lin2024RobustSC, Cao2024AdaCLIPAC, Kim2024TowardsGS, Gao2025MetaUASUA}; and \textit{(ii)} \textit{Previous LVLM-based methods}. For the frozen LVLMs, following \citep{Ren2024GroundedSA}, we instruct each model to predict bounding boxes and convert them into change masks using SAM. We ensure prediction fidelity by retrying if responses are not aligned with the desired parsing format. We further compare against single-image grounding-specialized LVLMs, including LISA \citep{Lai2023LISARS}, GLaMM \citep{Rasheed2023GLaMMPG}, LocalizationHeads \citep{Kang2025YourLV}, and EGG \citep{Grpl2026EntropyGradientGT}. As these methods are built on LLaVA-1.5, we use their multi-image-adapted variants mentioned above. Finally, we include Migician-7B \citep{Li2025MigicianRT}, a Qwen2-VL-7B-based model fine-tuned for multi-image grounding, also paired with SAM. For the localization-only methods, all models in Table~\ref{tab1} except GeSCF are trained on the VL-CMU-CD dataset, while those in Table~\ref{tab2} are evaluated using pretrained weights in their official papers. More details are offered in Appendix \ref{sup:a2}. 


\begin{table*}[t]
\renewcommand{\arraystretch}{1.0}
\setlength{\aboverulesep}{0.5pt}
\setlength{\belowrulesep}{0.5pt}
\setlength{\tabcolsep}{0.8mm}
\setlength{\belowcaptionskip}{1.0mm}
\footnotesize
\centering

\begin{minipage}[t]{0.59\textwidth}
\centering

\caption{
\textbf{Performance on ChangeVPR.}
Best is in \textcolor{red}{red} for localization-only and \textcolor{blue}{blue} for LVLM-based methods; \textcolor{darkgreen}{green} denotes gains over previous LVLM baselines.
}
\label{tab1}

\vspace{-6pt}

\resizebox{\linewidth}{!}{%
\begin{tabular}{
    >{\raggedright\arraybackslash}p{4cm}
    >{\centering\arraybackslash}p{2cm}
    >{\centering\arraybackslash}p{2cm} 
    >{\centering\arraybackslash}p{2cm}
}
\toprule
\textbf{Methods}
& \textbf{SF-XL}
& \textbf{St Lucia}
& \textbf{Nordland} \\
\midrule

\rowcolor{gray!15}
\multicolumn{4}{c}{\textit{Previous localization-only methods}} \\

DR-TANet & 24.5 & 19.5 & 16.8 \\
C-3PO & 25.3 & 10.9 & 13.6 \\

RSCD & 62.6 & 60.2 & 44.5 \\

GeSCF & \textcolor{red}{67.6} & \textcolor{red}{64.6} & \textcolor{red}{50.1} \\

\midrule
\midrule

\rowcolor{gray!15}
\multicolumn{4}{c}{\textit{Previous LVLM-based methods}} \\

LISA-7B & 27.0 & 48.3 & 11.4 \\

GLaMM-7B  & 28.7 & 13.8 & 10.9 \\

LocalizationHeads-7B & 7.8 & 2.9 & 4.5 \\
EGG-7B & 26.5 & 14.5 & 6.3 \\

\hdashline
Migician-7B & 34.2 & 28.4 & 26.0 \\

\hdashline

LLaVA-1.5-7B & 0.0 & 0.0 & 0.0 \\

Qwen2-VL-7B & 5.0 & 3.3 & 0.2 \\


LLaVA-OneVision-7B & 1.0 & 0.4 & 0.5 \\

LLaVA-OneVision1.5-4B & 0.0 & 0.6 & 0.0 \\

LLaVA-OneVision1.5-8B & 0.0 & 0.0 & 0.0 \\

LLaVA-OneVision2-8B & 23.9 & 39.2 & 23.5 \\

Qwen3-VL-2B-Instruct & 30.7 & 36.8 & 14.6 \\

Qwen3-VL-8B-Instruct & 53.4 & 60.7 & 33.6 \\

InternVL3-8B & 27.0 & 17.3 & 14.6 \\

InternVL3-14B & 24.3 & 23.5 & 1.4 \\

\midrule
\rowcolor{gray!15}
\multicolumn{4}{c}{\textit{Our LVLM-based methods}} \\

LLaVA-1.5-7B
& 62.3\rlap{\hspace{0.15em}{\scriptsize\textcolor{darkgreen}{(+62.3)}}}
& 57.7\rlap{\hspace{0.15em}{\scriptsize\textcolor{darkgreen}{(+57.7)}}}
& 20.9\rlap{\hspace{0.15em}{\scriptsize\textcolor{darkgreen}{(+20.9)}}} \\

Qwen2-VL-7B
& 57.2\rlap{\hspace{0.15em}{\scriptsize\textcolor{darkgreen}{(+52.2)}}}
& 58.9\rlap{\hspace{0.15em}{\scriptsize\textcolor{darkgreen}{(+55.6)}}}
& 27.1\rlap{\hspace{0.15em}{\scriptsize\textcolor{darkgreen}{(+26.9)}}} \\

LLaVA-OneVision-7B
& 63.5\rlap{\hspace{0.15em}{\scriptsize\textcolor{darkgreen}{(+62.5)}}}
& 65.9\rlap{\hspace{0.15em}{\scriptsize\textcolor{darkgreen}{(+65.5)}}}
& 43.2\rlap{\hspace{0.15em}{\scriptsize\textcolor{darkgreen}{(+42.7)}}} \\

LLaVA-OneVision1.5-4B
& 69.4\rlap{\hspace{0.15em}{\scriptsize\textcolor{darkgreen}{(+69.4)}}}
& 61.8\rlap{\hspace{0.15em}{\scriptsize\textcolor{darkgreen}{(+61.2)}}}
& 39.3\rlap{\hspace{0.15em}{\scriptsize\textcolor{darkgreen}{(+39.3)}}} \\

LLaVA-OneVision1.5-8B
& 66.1\rlap{\hspace{0.15em}{\scriptsize\textcolor{darkgreen}{(+66.1)}}}
& 61.2\rlap{\hspace{0.15em}{\scriptsize\textcolor{darkgreen}{(+61.2)}}}
& 42.2\rlap{\hspace{0.15em}{\scriptsize\textcolor{darkgreen}{(+42.2)}}} \\

LLaVA-OneVision2-8B
& 65.3\rlap{\hspace{0.15em}{\scriptsize\textcolor{darkgreen}{(+41.4)}}}
& 68.0\rlap{\hspace{0.15em}{\scriptsize\textcolor{darkgreen}{(+28.8)}}}
& 42.9\rlap{\hspace{0.15em}{\scriptsize\textcolor{darkgreen}{(+19.4)}}} \\

Qwen3-VL-2B-Instruct
& 46.9\rlap{\hspace{0.15em}{\scriptsize\textcolor{darkgreen}{(+16.2)}}}
& 50.7\rlap{\hspace{0.15em}{\scriptsize\textcolor{darkgreen}{(+13.9)}}}
& 16.0\rlap{\hspace{0.15em}{\scriptsize\textcolor{darkgreen}{(+1.4)}}} \\

Qwen3-VL-8B-Instruct
& 67.9\rlap{\hspace{0.15em}{\scriptsize\textcolor{darkgreen}{(+14.5)}}}
& 67.5\rlap{\hspace{0.15em}{\scriptsize\textcolor{darkgreen}{(+6.8)}}}
& 42.5\rlap{\hspace{0.15em}{\scriptsize\textcolor{darkgreen}{(+8.9)}}} \\

InternVL3-8B
& 69.1\rlap{\hspace{0.15em}{\scriptsize\textcolor{darkgreen}{(+42.1)}}}
& 67.8\rlap{\hspace{0.15em}{\scriptsize\textcolor{darkgreen}{(+50.5)}}}
& 27.9\rlap{\hspace{0.15em}{\scriptsize\textcolor{darkgreen}{(+13.3)}}} \\

InternVL3-14B
& \textcolor{blue}{69.7}\rlap{\hspace{0.15em}{\scriptsize\textcolor{darkgreen}{(+45.4)}}}
& \textcolor{blue}{71.7}\rlap{\hspace{0.15em}{\scriptsize\textcolor{darkgreen}{(+48.2)}}}
& \textcolor{blue}{48.4}\rlap{\hspace{0.15em}{\scriptsize\textcolor{darkgreen}{(+47.0)}}} \\

\bottomrule
\end{tabular}%
}

\end{minipage}
\hfill
\begin{minipage}[t]{0.395\textwidth}
\centering

\caption{
\textbf{Performance on MVTecAD and Brain AD.} \textcolor{red}{Red}, \textcolor{blue}{blue}, and \textcolor{darkgreen}{green} are used as in Table \ref{tab1}.
}
\label{tab2}

\vspace{-0.21cm}

\resizebox{\linewidth}{!}{%
\begin{tabular}{
    >{\raggedright\arraybackslash}p{3.295cm}
    >{\centering\arraybackslash}p{1.455cm}
    >{\centering\arraybackslash}p{1.905cm}
}
\toprule
\textbf{Methods}
& \textbf{MVTecAD}
& \textbf{Brain AD} \\
\midrule

\rowcolor{gray!15}
\multicolumn{3}{c}{\textit{Previous localization-only methods}} \\

GeSCF 
& 29.8 & 47.9 \\

\hdashline




MetaUAS
& \textcolor{red}{54.9} & 50.8 \\

CLIP-AD
& 36.0 & 28.7 \\

AdaCLIP 
& 44.0 & \textcolor{red}{52.3} \\


\midrule
\midrule
\rowcolor{gray!15}
\multicolumn{3}{c}{\textit{Previous LVLM-based methods}}\\

LISA-7B
& 11.0 & 19.2  \\

GLaMM-7B
& 7.8 & 7.5 \\

LocalizationHeads-7B & 1.1 & 10.1  \\

EGG-7B & 6.5 & 1.9 \\

\hdashline
Migician-7B 
& 24.8 & 53.3 \\

\hdashline

LLaVA-1.5-7B & 0.0 & 0.0  \\

Qwen2-VL-7B 
& 7.7 & 42.0 \\


LLaVA-OneVision-7B
& 0.1 & 2.4 \\

LLaVA-OneVision1.5-4B
& 0.0 & 2.3 \\

LLaVA-OneVision1.5-8B
& 1.0 & 1.4 \\

LLaVA-OneVision2-8B
& 27.5 & 44.6 \\

Qwen3-VL-2B-Instruct
& 11.6 & 43.9 \\

Qwen3-VL-8B-Instruct
& 34.5 & 49.3 \\

InternVL3-8B
& 13.0 & 16.4 \\

InternVL3-14B
& 13.5 & 20.7 \\
\midrule
\rowcolor{gray!15}
\multicolumn{3}{c}{\textit{Our LVLM-based methods}} \\

LLaVA-1.5-7B
& 31.9\rlap{\hspace{0.15em}{\scriptsize\textcolor{darkgreen}{(+31.9)}}}
& 26.2\rlap{\hspace{0.15em}{\scriptsize\textcolor{darkgreen}{(+26.2)}}} \\

Qwen2-VL-7B
& 33.8\rlap{\hspace{0.15em}{\scriptsize\textcolor{darkgreen}{(+26.1)}}}
& 68.2\rlap{\hspace{0.15em}{\scriptsize\textcolor{darkgreen}{(+26.2)}}} \\

LLaVA-OneVision-7B
& 35.7\rlap{\hspace{0.15em}{\scriptsize\textcolor{darkgreen}{(+35.6)}}}
& 68.0\rlap{\hspace{0.15em}{\scriptsize\textcolor{darkgreen}{(+65.6)}}} \\

LLaVA-OneVision1.5-4B
& 33.0\rlap{\hspace{0.15em}{\scriptsize\textcolor{darkgreen}{(+33.0)}}}
& 72.3\rlap{\hspace{0.15em}{\scriptsize\textcolor{darkgreen}{(+70.0)}}} \\

LLaVA-OneVision1.5-8B
& 36.7\rlap{\hspace{0.15em}{\scriptsize\textcolor{darkgreen}{(+35.7)}}}
& 75.0\rlap{\hspace{0.15em}{\scriptsize\textcolor{darkgreen}{(+73.6)}}} \\

LLaVA-OneVision2-8B
& 35.8\rlap{\hspace{0.15em}{\scriptsize\textcolor{darkgreen}{(+8.3)}}}
& 70.9\rlap{\hspace{0.15em}{\scriptsize\textcolor{darkgreen}{(+26.3)}}} \\

Qwen3-VL-2B-Instruct
& 18.7\rlap{\hspace{0.15em}{\scriptsize\textcolor{darkgreen}{(+7.1)}}}
& 67.6\rlap{\hspace{0.15em}{\scriptsize\textcolor{darkgreen}{(+23.7)}}} \\

Qwen3-VL-8B-Instruct
& 35.3\rlap{\hspace{0.15em}{\scriptsize\textcolor{darkgreen}{(+0.8)}}}
& 75.7\rlap{\hspace{0.15em}{\scriptsize\textcolor{darkgreen}{(+26.4)}}} \\

InternVL3-8B
& 34.2\rlap{\hspace{0.15em}{\scriptsize\textcolor{darkgreen}{(+21.2)}}}
& 73.1\rlap{\hspace{0.15em}{\scriptsize\textcolor{darkgreen}{(+56.7)}}} \\

InternVL3-14B
& \textcolor{blue}{40.8}\rlap{\hspace{0.15em}{\scriptsize\textcolor{darkgreen}{(+27.3)}}}
& \textcolor{blue}{78.3}\rlap{\hspace{0.15em}{\scriptsize\textcolor{darkgreen}{(+57.6)}}} \\

\bottomrule
\end{tabular}%
}

\end{minipage}

\vspace{-5pt}
\end{table*}

\vspace{-1pt}
\subsection{Main Results}



Tables \ref{tab1} and \ref{tab2} present the main results---highlighting the key advantages of our framework as follows:

\textbf{Unlocking LVLMs' Full Potential}. Our framework consistently outperforms all ten LVLM-based baselines. The gap is particularly striking for the LLaVA-OneVision families: localization through textual decoding almost collapses, whereas our method recovers robust performance on the same frozen LVLMs. This result shows that change signals are not missing from LVLMs; instead, they remain poorly accessible through a textual interface. Further, our training-free method applied directly to the original Qwen2-VL-7B substantially outperforms Migician-7B---which acquires multi-image localization capability using explicit fine-tuning on the MGrounding-630K dataset \citep{Li2025MigicianRT}. This finding suggests that effectively recovering latent understanding can be more advantageous than labor-intensive fine-tuning. Moreover, our LLaVA-1.5-7B significantly outperforms previous single-image grounding-specialized LVLMs---including both fine-tuned methods (LISA and GLaMM) and training-free approaches (LocalizationHeads and EGG). Importantly, LocalizationHeads similarly identifies text-referring heads for localization; however, as demonstrated in Tables \ref{tab1} and \ref{tab2}, these heads hardly capture changed regions. This result shows that heads dedicated to single-image grounding do not necessarily encode the relational evidence required to identify \textit{changes} (see Appendix \ref{sup:c4} for further discussion). Our method explicitly captures such evidence by selecting heads that strongly activate to change and remain spatially consistent under input-order reversal.

\textbf{Strong Localization Ability.} Our method achieves performance comparable to previous localization-only approaches. As shown in Table \ref{tab1}, our InternVL3-14B performs on par with dedicated methods such as GeSCF and RSCD---which leverage vision foundation models' features \citep{Kirillov2023SegmentA, Oquab2023DINOv2LR}---and even outperforms them on the SF-XL and St Lucia splits. Furthermore, our LVLM-based approach enables seamless adaptation across change scenarios through simple prompt-tuning (e.g., ``\textit{describe the change that satisfies} {\fontsize{7.5pt}{9pt}\selectfont\hly{\texttt{\textbf{[suburban scenes]}}}}.''$\Rightarrow$\textit{``describe the change that satisfies} {\fontsize{7.5pt}{9pt}\selectfont\hly{\texttt{\textbf{[brain anomalies]}}}}.''). Despite the substantial domain shift from natural scenes to anomaly imagery---where specialized models are typically required---our method adapts to each scenario by using LVLMs' world knowledge---achieving strong results on Brain AD (see Table~\ref{tab2}). In contrast, localization-only methods, such as GeSCF, remain suboptimal for anomaly detection despite strong results on their target benchmark. Our framework is the \textit{first}, \textit{training-free} LVLM-based approach to match pure localization models across two distinct domains. See Appendix \ref{sup:d6} for qualitative results.

\textbf{Endowing LVLMs with the Ability to See.} Different from previous localization-only approaches---which can \textit{see} changes but cannot \textit{say} what they denote---we take the opposite direction: starting from LVLMs that excel at change captioning (see results in Figure \ref{sup:seesay}), we amplify their capabilities to achieve reliable change localization. This approach consolidates spatial localization and linguistic description in a concurrent process---marking a solid step towards human-like change understanding.



\subsection{Ablation Studies}

\begin{wraptable}{r}{0.385\textwidth}
\vspace{-0.58cm}

\setlength{\aboverulesep}{0.5pt}
\setlength{\belowrulesep}{0.5pt}
\setlength{\tabcolsep}{0.8mm}
\setlength{\belowcaptionskip}{1.0mm}
\centering


\caption{\textbf{Ablation study on head filtering criteria and selection strategies.}}
\label{tab3}
\vspace{-0.5em}

\resizebox{\linewidth}{!}{%
\begin{tabular}{
    >{\raggedright\arraybackslash}p{0.4cm}
    >{\centering\arraybackslash}p{1.1cm}
    >{\centering\arraybackslash}p{1.1cm}
    >{\centering\arraybackslash}p{1cm}
    >{\centering\arraybackslash}p{1cm}
    >{\centering\arraybackslash}p{1.4cm}
}
\toprule
\multirow{2.3}{*}{\textbf{No.}}
& \multicolumn{2}{c}{\textbf{Criteria}}
& \multicolumn{2}{c}{\textbf{Selection}}
& \multirow{2.3}{*}{\textbf{F1-Score}} \\
\cmidrule(lr){2-3}
\cmidrule(lr){4-5}
& 1 & 2 & Fixed & Adapt & \\
\midrule

\textcolor{gray}{1}
& \multicolumn{2}{c}{\textit{Random}}
& \checkmark &  & 27.2 \\

\textcolor{gray}{2}
& \checkmark & & \checkmark &  & 50.6 \\

\textcolor{gray}{3}
& & \checkmark & \checkmark &  & 47.3 \\
\hdashline
\textcolor{gray}{4}
& \textit{No sub.} & & \checkmark &  & 44.5 \\

\textcolor{gray}{5}
& \textit{No sub.} & \checkmark & \checkmark &  & 46.5 \\
\hdashline

\textcolor{gray}{6}
& \checkmark & \checkmark & & \checkmark & 43.8 \\

\rowcolor{violet!10}
\textcolor{gray}{7}
& \checkmark & \checkmark & \checkmark &
& \textcolor{blue}{52.6} \\

\bottomrule
\end{tabular}%
}

\vspace{0.3cm}


\caption{\textbf{Ablation study on the number of top-\textit{k} heads for aggregation.}}
\label{tab4}
\vspace{-0.5em}

\resizebox{\linewidth}{!}{%
\begin{tabular}{
    >{\centering\arraybackslash}p{1cm}
    >{\centering\arraybackslash}p{1cm}
    >{\centering\arraybackslash}p{1cm}
    >{\centering\arraybackslash}p{1cm}
    >{\centering\arraybackslash}p{1cm}
}
\toprule
\textit{k}=1
& \textit{k}=2
& \textit{k}=3
& \textit{k}=4
& \textit{k}=5 \\
\cmidrule(lr){1-5}
50.3
& 51.4
& \textcolor{blue}{52.6}
& 52.3
& 52.2 \\
\bottomrule
\end{tabular}%
}

\vspace{-10pt}
\end{wraptable}


\textbf{Effect of Criteria and Selection Strategies.} We conducted comprehensive ablation studies across all datasets in Tables \ref{tab1} and \ref{tab2} with ten LVLMs (Tables \ref{tab3} and \ref{tab4})---No. \textcolor{gray}{7} representing our default setting. First, each criterion alone substantially outperforms random head selection, while combining both yields the best performance---confirming their complementary roles (No. \textcolor{gray}{1}--\textcolor{gray}{3}). Without subtracting the unchanged baseline (\textit{No sub.}), attention artifacts remain and degrade results (No. \textcolor{gray}{4}--\textcolor{gray}{5}). Moreover, we compare our method under two selection strategies: \textit{fixed}, where heads are selected through the VL-CMU-CD training set and shared across all datasets, and \textit{adapt}, where the top-$k$ heads are selected per sample. Here, fixed selection performs better---suggesting that dataset-level statistics provide a more reliable estimate, whereas the sample-wise selection is more susceptible to noise (No. \textcolor{gray}{6}). Lastly, in line with findings in Section \ref{sec4.2}, using multiple heads surpasses a single head, largely saturating at $k$$=$$3$ (at most 0.7\% of total heads).

\textbf{Effect of SAD and SAM Refinement.} As validated in GeSCF \citep{Kim2024TowardsGS}, SAM can refine coarse change seeds into instance-aligned masks. However, SAM does not identify changes by itself; its effectiveness depends on whether the input seed provides accurate signals for selecting valid mask proposals. Table~\ref{tab:sad} distinguishes raw seed quality from refinement compatibility. While GeSCF starts from stronger seed maps---as it directly extracts similarity maps from a vision foundation model---our framework surpasses it in the final change mask. Furthermore, SAD and SAM exhibit clear synergy: SAD stabilizes the spatial support of sparse LVLM change cues, allowing SAM to retain more valid proposals (see Figure \ref{fig:sad_fig}), while it may offer little benefit for seeds that are already spatially stabilized.

\begin{table*}[t]
\vspace{-0.8cm}

\setlength{\aboverulesep}{0.5pt}
\setlength{\belowrulesep}{0.5pt}
\setlength{\tabcolsep}{0.8mm}
\setlength{\belowcaptionskip}{1.0mm}
\centering

\begin{minipage}[t]{0.635\textwidth}
\vspace{0pt}
\centering

\captionof{table}{
    \textbf{Ablation study on SAD and SAM refinement.} Avg. $\Delta$ denotes the average performance difference from the raw seeds.
}
\label{tab:sad}
\vspace{-0.5em}

\resizebox{\linewidth}{!}{%
\begin{tabular}{
    >{\raggedright\arraybackslash}p{3cm}
    >{\centering\arraybackslash}p{1.5cm}
    >{\centering\arraybackslash}p{1.5cm}
    >{\centering\arraybackslash}p{1.847cm}
    >{\centering\arraybackslash}p{1.847cm}
    >{\centering\arraybackslash}p{1.847cm}|
    >{\centering\arraybackslash}p{1.2cm}
}
\toprule
\textbf{Methods}
& \textbf{SF-XL}
& \textbf{St Lucia}
& \textbf{Nordland}
& \textbf{MVTecAD}
& \textbf{Brain AD}
& \textbf{Avg. $\Delta$} \\
\midrule

GeSCF (raw)
& 56.7
& 40.8
& 37.6
& 23.1
& 28.2
& -- \\

\rowcolor{gray!10}
\:+ SAD
& 52.5
& 28.8
& 32.6
& 18.8
& 28.1
& \textcolor{red}{-5.1} \\

\rowcolor{gray!10}
\:+ SAM
& 67.6
& 64.6
& 50.1
& 29.8
& 47.9
& \textcolor{darkgreen}{+14.7} \\

\rowcolor{gray!10}
\:+ SAD \& SAM
& 66.6
& 52.9
& 45.2
& 26.6
& 46.0
& \textcolor{darkgreen}{+10.2} \\
\midrule

InternVL3-14B (raw)
& 37.4
& 28.6
& 20.1
& 17.7
& 20.1
& -- \\

\rowcolor{gray!10}
\:+ SAD
& 45.8
& 30.6
& 27.9
& 25.1
& 49.5
& \textcolor{darkgreen}{+11.0} \\

\rowcolor{gray!10}
\:+ SAM
& 56.1
& 62.2
& 41.1
& 28.0
& 57.0
& \textcolor{darkgreen}{+24.1} \\

\rowcolor{violet!10}
\:+ SAD \& SAM
& 69.7
& 71.7
& 48.4
& 40.8
& 78.3
& \textcolor{darkgreen}{+37.0} \\

\bottomrule
\end{tabular}%
}

\vspace{-0.1cm}

\captionof{table}{
    \textbf{Ablation study on prompts.} We report the mean and standard deviation over five prompt phrasings.
}
\label{tab:sad_second}

\resizebox{\linewidth}{!}{%
\begin{tabular}{
    >{\raggedright\arraybackslash}p{4cm}|
    >{\centering\arraybackslash}p{1.8cm}
    >{\centering\arraybackslash}p{1.8cm}
    >{\centering\arraybackslash}p{1.8cm}
    >{\centering\arraybackslash}p{1.8cm}
    >{\centering\arraybackslash}p{1.8cm}
}
\toprule
\textbf{Prompt} (InternVL3-14B)
& \textbf{SF-XL}
& \textbf{St Lucia}
& \textbf{Nordland}
& \textbf{MVTecAD}
& \textbf{Brain AD}\\

\midrule
\makecell{``Describe the change.''} & $31.8$$\pm$$1.6$ & $43.2$$\pm$$1.3$& $4.8$$\pm$$2.2$ & $18.8$$\pm$$0.7$ & $23.8$$\pm$$2.7$ \\
\midrule

\makecell{``Describe the change \\ that satisfies the {\fontsize{7.5pt}{9pt}\selectfont\hly{\texttt{\textbf{[context]}}}}.''} & \makecell{$68.5$$\pm$$1.5$ \\ \small\textcolor{darkgreen}{(+36.7)}} & \makecell{$71.6$$\pm$$1.0$ \\ \small\textcolor{darkgreen}{(+28.4)}}& \makecell{$45.9$$\pm$$3.5$ \\ \small\textcolor{darkgreen}{(+41.1)}} & \makecell{$40.7$$\pm$$0.3$ \\ \small\textcolor{darkgreen}{(+21.9)}} & \makecell{$77.3$$\pm$$1.8$ \\ \small\textcolor{darkgreen}{(+53.5)}} \\

\bottomrule
\end{tabular}%
}

\end{minipage}
\hfill
\begin{minipage}[t]{0.355\textwidth}
\vspace{6pt}
\centering

\includegraphics[
    width=\linewidth
]{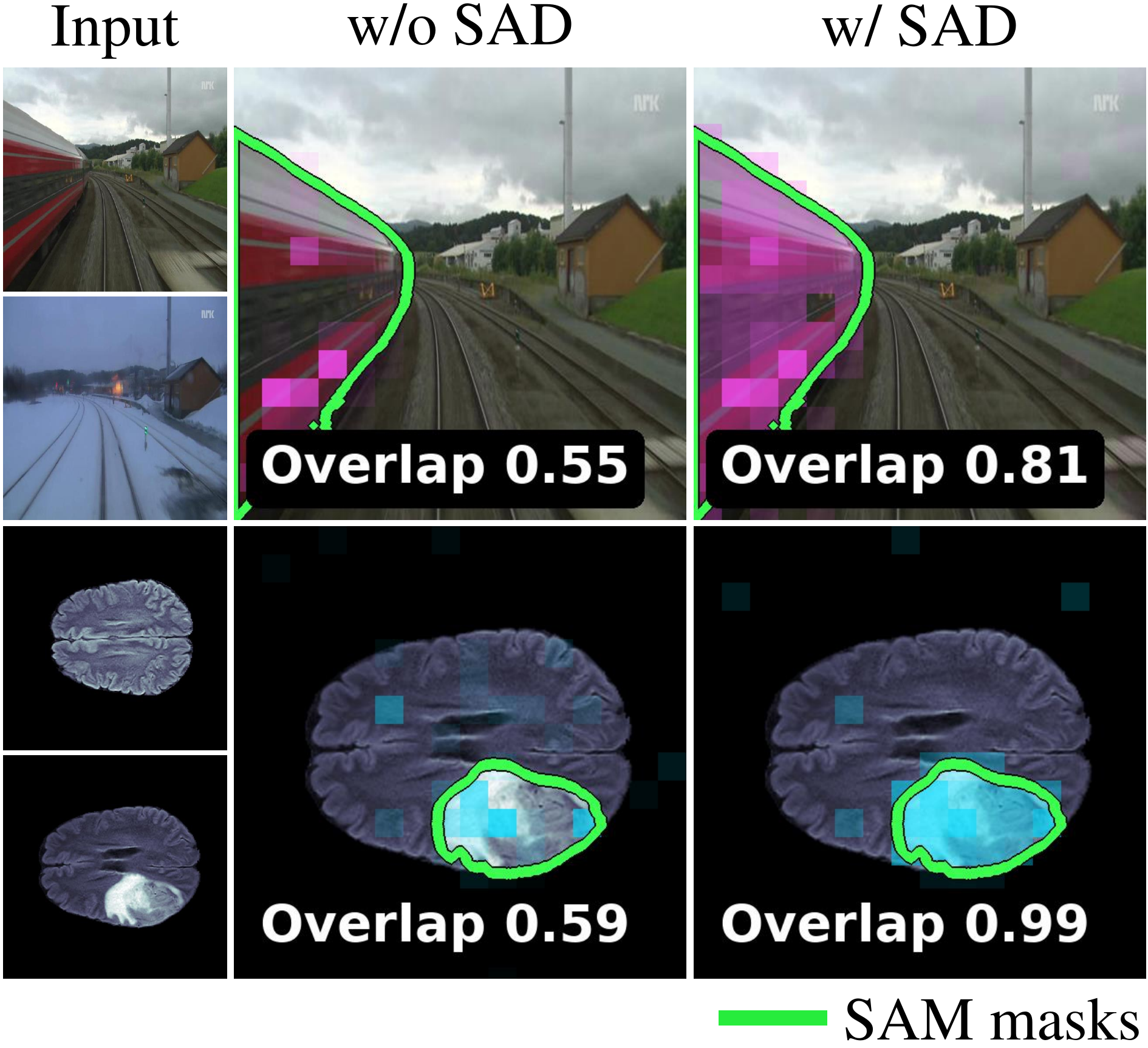}

\vspace{-0.19cm}

\captionof{figure}{
    \textbf{Effect of SAD.}
    SAD stabilizes sparse attention seed maps.
}
\label{fig:sad_fig}

\end{minipage}

\vspace{-0.25cm}
\end{table*}

\textbf{Effect of Prompts.} Our framework is robust to syntactic variation yet responsive to the semantic definition of changes (see Table \ref{tab:sad_second}). Generic instructions such as ``\textit{describe the change.}'' produce poor results, whereas instructing the model to identify changes according to the given {\fontsize{7.5pt}{9pt}\selectfont\hly{\texttt{\textbf{[context]}}}}---specifying meaningful changes to detect and irrelevant changes to
ignore---substantially improves performance. This finding suggests that reliable change localization, similar to context-aware change captioning \citep{Kim2026C3BenchAC}, requires context-conditioned reasoning to accurately identify the task-relevant changes under a given scenario or dataset definition---highlighting the semantic complexity of the task and the significance of our prompt-controllable design over prior localization-only methods.

\subsection{A Lens into How LVLMs See and Say Changes}
\label{sec:5.4}

\begin{wrapfigure}{r}{0.5\textwidth}
    \vspace{-0.3cm}
    \centering
    \includegraphics[width=\linewidth]{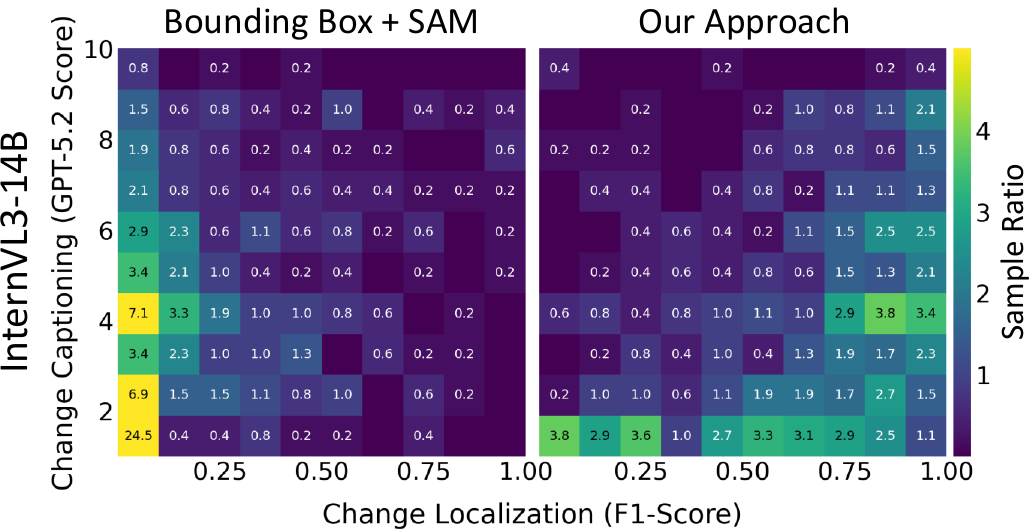}
    \vspace{-0.6cm}
    \caption{\textbf{\textit{See}--\textit{say} distribution on ChangeVPR.} \textit{Seeing} tracks \textit{saying} quality under our approach.}
    \vspace{-0.2cm}
    \label{fig_last}
\end{wrapfigure}

Our method also provides a diagnostic lens into how LVLMs connect spatial evidence to linguistic descriptions. Intuitively, accurately describing a change should generally require first identifying where that change occurs. Figure~\ref{fig_last} makes this relationship visible: localization based on bounding boxes followed by SAM remains poor even when the model produces correct change captions---obscuring the relationship and creating the misleading impression that LVLMs can \textit{say} without \textit{seeing}. In contrast, with our method, localization performance improves in tandem with captioning quality---revealing a clear correlation between \textit{seeing} and \textit{saying} (Pearson's $r$$=$$0.38$). We leave further details and in-depth analysis below:


To construct Figure~\ref{fig_last}, we quantify \textit{see} and \textit{say} performance on the identical image pairs. Given the limited availability of diverse natural image datasets that provide both pixel-wise change masks and change captions, we follow the data curation pipeline of \textsc{C3-Bench}~\citep{Kim2026C3BenchAC}, with 3 data annotators, to annotate change captions for 523 image pairs from ChangeVPR---complementing its existing pixel-wise change masks\footnote{We will publicly release these annotations to support reproducibility and future research.}. For each pair, we measure \textit{see} performance using the localization predictions of the Bounding Box $+$ SAM baseline and our method against the ground-truth masks. We also measure \textit{say} performance using the \textsc{C3-Bench} Aggregation score, evaluated by GPT-5.2. Finally, we group samples by their localization and captioning scores and visualize the proportion falling into each region of the resulting joint score distribution.

\begin{figure}[!t]
    \centering
    \includegraphics[width=\textwidth]{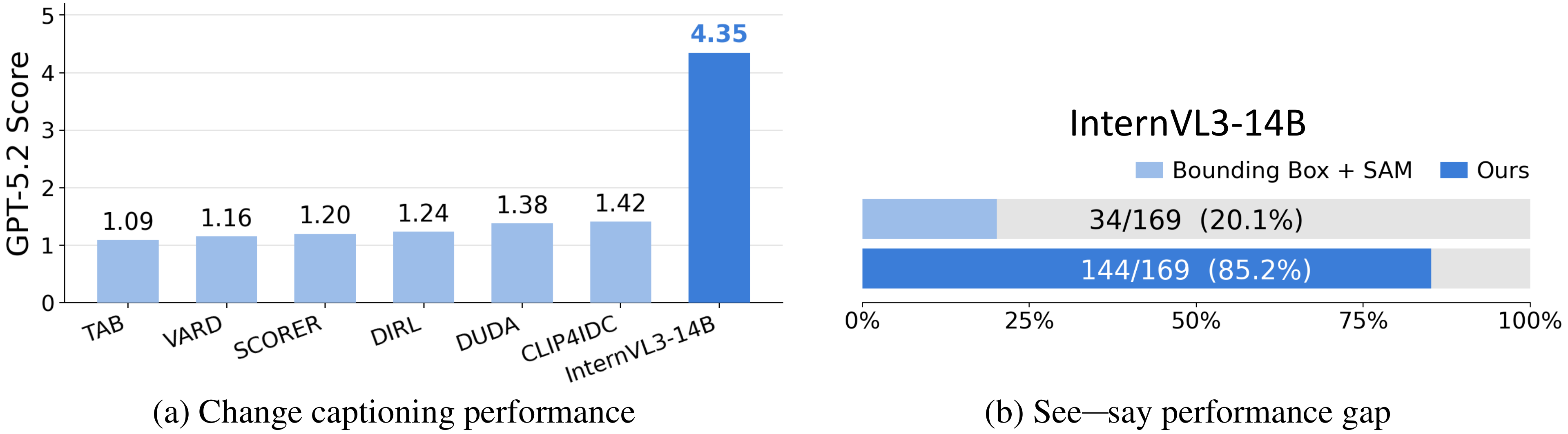}
    \caption{\textbf{(a) Change captioning performance.} Recent LVLM substantially outperforms conventional change captioning models \citep{Kim2026C3BenchAC}. \textbf{(b) The \textit{see}--\textit{say} performance gap.} Proportion of samples with localization F1-Scores $\geq50$ among the 169 samples with captioning scores $\geq 5$, as evaluated by GPT-5.2 Aggregation score \citep{openai2025gpt52}.}
    \label{sup:seesay}
\end{figure}

Using ChangeVPR with the additional caption annotations described above, we first compare recent LVLMs with conventional change captioning models \citep{Park2019RobustCC, Guo2022CLIP4IDCCF, Tu2023SelfsupervisedCR, Tu2023ViewpointAdaptiveRD, Rahmanzadehgervi2024TABTA, Tu2024DistractorsImmuneRL}. Figure~\ref{sup:seesay}(a) shows that recent LVLMs substantially outperform conventional models, consistent with the findings of \citep{Kim2026C3BenchAC}---highlighting substantial progress in describing visual changes. Yet, this strength does not translate reliably into explicit spatial localization through textual coordinate generation, as shown in Figure~\ref{fig:intro_teaser} and Tables~\ref{tab1} and~\ref{tab2} of the main paper. The coexistence of accurate descriptions and poor localization can therefore create the misleading impression that LVLMs can \textit{say} without \textit{seeing}. Figure~\ref{sup:seesay}(b) further examines this discrepancy among the 169 samples with captioning scores $\geq 5$. Bounding Box prompting followed by SAM achieves successful localization (F1-Score $\geq50$) in only 20.1\% of these cases, whereas our method raises this proportion to 85.2\%---a 65.1 percentage-point gain---recovering accurate localization for the vast majority of samples with high-scoring captions. 

However, these results do not necessarily imply a \textit{bidirectional relationship} between caption quality and localization performance. Among the 354 samples with poor captions, our method successfully localizes changes in 215 cases (60.7\%), compared with 144 of 169 cases (85.2\%) among samples with good captions. These results provide two key insights: (1) Good captions are often accompanied by successful localization, suggesting that “\textit{seeing}” and “\textit{saying}” are related. (2) Successful localization is also possible for samples with poor captions, indicating that change-informative spatial signals can remain available even when they are not well expressed in text, and that our framework can reify this hidden knowledge.


\vspace{-0.05cm}
\section{Conclusion}

In this paper, we showed that frozen LVLMs encode rich signals for change localization that remain largely hidden from textual decoding, and proposed two principled criteria to identify them. Building on this insight, we introduced a simple training-free framework that combines text-to-image attention maps with semantic affinities in their frozen vision encoder for change localization. By exposing and exploiting this latent spatial knowledge, our method endows LVLM with the ability to accurately \textit{see} changes---all without additional training data and sophisticated training strategies. We believe our work lays a solid foundation for comprehensive understanding of change in our \textit{ever-evolving} world. Further discussion (e.g., origination of change-informative heads) is provided in Appendix \ref{sup:f}.  


\subsection*{AI use statement}

In this work, we used generative AI tools solely for language polishing, including improving grammar, clarity, and readability. We did not use generative AI tools for research ideation, literature review, data collection or analysis, code generation, figure creation, experimental design, or interpretation of results, and the remaining disclosure categories are not applicable to this work. We carefully reviewed and revised all AI-assisted text to ensure its accuracy, consistency, and fidelity to our original scientific claims. We take full responsibility for the final content of this work, including any text produced with the aid of generative AI.

\subsection*{Reproducibility Statement}

To facilitate reproducibility, we provide a detailed description of the proposed framework, including the head selection criteria and change mask generation procedure, in the main paper. The Appendix further explains the implementation details, model configurations, hyperparameters, prompts, dataset preprocessing, and evaluation protocols used in all experiments. We also provide additional analyses and qualitative results to clarify the behavior of each component. All source code, configuration files, and supporting materials required to reproduce our results have been prepared and will be publicly released upon publication.

\bibliography{iclr2027_conference}
\bibliographystyle{iclr2027_conference}

\newpage
\appendix

\providecommand{\cmirule}{%
    \noindent\rule{\linewidth}{0.4pt}\par
}

\providecommand{\tocitem}[3]{%
    \noindent
    \makebox[2.5em][l]{#1}%
    \parbox[t]{\dimexpr\linewidth-2.5em\relax}{%
        #2\dotfill #3%
    }\par
    \vspace{-1pt}
}

\providecommand{\tocsubitem}[3]{%
    \noindent
    \hspace*{1.5em}%
    \makebox[3em][l]{#1}%
    \parbox[t]{\dimexpr\linewidth-4.5em\relax}{%
        #2\dotfill #3%
    }\par
    \vspace{-1.5pt}
}

{\LARGE\textbf{Appendix}\par}

\section*{Table of Contents}
\vspace{-20pt}
\cmirule
\vspace{-5pt}

\tocitem
    {\ref{sup:a}}
    {\textbf{Further Details of Experimental Setup}}
    {\pageref{sup:a}}

\tocsubitem
    {\ref{sup:a1}}
    {Further Details of Benchmarks}
    {\pageref{sup:a1}}

\tocsubitem
    {\ref{sup:a2}}
    {Further Details of Baselines}
    {\pageref{sup:a2}}


\tocitem
    {\ref{sup:b}}
    {\textbf{Further Details of Our Framework}}
    {\pageref{sup:b}}

\tocsubitem
    {\ref{sup:b1}}
    {Detailed Equation of Algorithm}
    {\pageref{sup:b1}}

\tocsubitem
    {\ref{sup:b2}}
    {Hyperparameters}
    {\pageref{sup:b2}}
    
\tocsubitem
    {\ref{sup:b3}}
    {Prompts}
    {\pageref{sup:b3}}

\tocitem
    {\ref{sup:c}}
    {\textbf{Further Analysis}}
    {\pageref{sup:c}}

\tocsubitem
    {\ref{sup:c2}}
    {Generality of the Head Filtering Criteria}
    {\pageref{sup:c2}}

\tocsubitem
    {\ref{sup:dataset}}
    {Generality of the Head Filtering Dataset}
    {\pageref{sup:dataset}}

\tocsubitem
    {\ref{sup:c4}}
    {Further Comparison with LocalizationHeads \citep{Kang2025YourLV}}
    {\pageref{sup:c4}}

\tocsubitem
    {\ref{sup:c5}}
    {Latency Analysis}
    {\pageref{sup:c5}}

    
\tocsubitem
    {\ref{sup:d3}}
    {Temporal Consistency}
    {\pageref{sup:d3}}

\tocsubitem
    {\ref{sup:further_dev}}
    {Further Analysis of Attention Sum Deviation}
    {\pageref{sup:further_dev}}

\tocsubitem
    {\ref{sup:further_prompt}}
    {Further Analysis of Prompt Specificity}
    {\pageref{sup:further_prompt}}

\tocitem
    {\ref{sup:d}}
    {\textbf{Further Experimental Results}}
    {\pageref{sup:d}}

\tocsubitem
    {\ref{sup:d2}}
    {Further Ablation Studies}
    {\pageref{sup:d2}}

\tocsubitem
    {\ref{sup:d7}}
    {Robustness to Viewpoint Variation}
    {\pageref{sup:d7}}

\tocsubitem
    {\ref{sup:fur_quan}}
    {Further Quantitative Results}
    {\pageref{sup:fur_quan}}

\tocsubitem
    {\ref{sup:d6}}
    {Qualitative Results}
    {\pageref{sup:d6}}

\tocitem
    {\ref{sup:e}}
    {\textbf{Further Related Work}}
    {\pageref{sup:e}}
    
\tocitem
    {\ref{sup:f}}
    {\textbf{Where Do Change-Informative Heads Originate From?}}
    {\pageref{sup:f}}

\tocitem
    {\ref{sup:g}}
    {\textbf{Limitations}}
    {\pageref{sup:g}}
\vspace{-7pt}

\cmirule
\newpage

\section{Further Details of Experimental Setup}
\label{sup:a}

All experiments in this paper were conducted using three NVIDIA H200 GPUs, each with 141 GB of memory, and 16 CPU cores from an Intel Xeon Platinum 8462Y processor. For consistency, all LVLMs employ a temperature of 0; we increased the temperature for unparsable outputs in bounding box prediciton. Images are standardized to a resolution of $512$$\times$$ 512$ pixels; when this resolution is incompatible with a model's patch-size requirement, we use the closest valid resolution to $512$$\times$$ 512$, while conducting all evaluations at $512$$\times$$ 512$. For every SAM-based mask refinement, we leverage SAM 2.1 with the Hiera-Large architecture in automatic mode. We use a point grid with \texttt{points\_per\_side}=64 and \texttt{points\_per\_batch}=128, and set both \texttt{pred\_iou\_thresh} and \texttt{stability\_score\_thresh} to 0.7. For MedSAM (in Brain AD), we use the \texttt{MedSAM2\_latest} checkpoint based on the SAM 2.1 Hiera-Tiny architecture, also in automatic mask generation mode with \texttt{points\_per\_side}=64, and set \texttt{pred\_iou\_thresh} and \texttt{stability\_score\_thresh} to 0.6. Lastly, for head filtering, we randomly select 1,000 image pairs from the VL-CMU-CD training set and retain the heads consistently selected across five trials.

\vspace{-5pt}
\subsection{Further Details of Benchmarks}
\label{sup:a1}


To evaluate the generalizability of our framework, we adopt two zero-shot change-centric benchmarks: \textit{(i)} the \textit{GeSCD benchmark}, which evaluates spatial robustness under a strict cross-domain evaluation protocol. Following this, we conduct head filtering solely on the VL-CMU-CD training set and directly transfer the selected heads to ChangeVPR. We further offer results on the Temporal Consistency (TC) score \citep{Kim2024TowardsGS}---defined as the IoU between bidirectional change masks obtained via input-order reversal---in Appendix~\ref{sup:d3}; and \textit{(ii)} the \textit{zero-shot anomaly detection benchmark}, which evaluates anomalous-region localization using MVTecAD and Brain AD. For each test image, we retrieve its most similar normal reference from the corresponding training split using frozen DINOv3 \citep{Simoni2025DINOv3} features---following the reference-selection paradigm in MetaUAS \citep{Gao2025MetaUASUA}. Following conventions \citep{Chen2023CLIPADAL, Cao2024AdaCLIPAC}, we measure the $\text{F1-Score}_{\text{max}}$ for all anomaly baselines to report their best achievable performance.

\subsection{Further Details of Baselines}
\label{sup:a2}

Here, we provide detailed implementation of all baselines. For the prompts used with LVLM-based methods, please refer to Appendix~\ref{sup:b3}.

\textbf{Multi-Image Adaptation of LLaVA-1.5-7B.} To enable multi-image inference with LLaVA-1.5-7B and its derivatives---including LISA, GLaMM, LocalizationHeads, and EGG---we insert two consecutive \texttt{<image>} placeholders into the prompt and provide the corresponding image pair. Each image is independently processed by the original CLIP ViT-L/14 vision encoder and MLP projector. The resulting visual-token sequences are concatenated and placed before the textual instruction, enabling the language decoder to jointly attend to both images. This adaptation requires neither architectural modification nor parameter updates.

\textbf{Single-Image Grounding LVLMs.} We adapt all single-image grounding baselines to our multi-image setting using the formulation described above. For LISA \citep{Lai2023LISARS}, we use the official implementation and the publicly available \texttt{LISA\_Plus\_7b} checkpoint, which combines LLaVA-1.5-7B with a SAM ViT-H mask decoder. Each generated \texttt{[SEG]} embedding is independently decoded with respect to both frames, yielding one mask per \texttt{[SEG]} token and frame. We threshold the decoder logits at zero and take the union of all generated masks within each frame to obtain the final change mask. For GLaMM \citep{Rasheed2023GLaMMPG}, we use the \texttt{GLaMM-FullScope} checkpoint and follow the same mask-prediction procedure as for LISA.

Following the original LocalizationHeads protocol \citep{Kang2025YourLV}, we randomly sample 1,000 image--text pairs from the RefCOCO training set and identify candidate heads based on their attention sum and selection frequency. We repeat the process over five independent trials and report the average results to assess the consistency of the selected heads. We then fix the top three heads and evaluate LLaVA-1.5-7B with the multi-image input formulation described above. The resulting aggregated attention maps are converted into bounding boxes---which are subsequently employed as prompts for SAM---following the original inference pipeline. We provide a more detailed analysis between our framework and LocalizationHeads in Appendix \ref{sup:c4}.

Finally, for EGG \citep{Grpl2026EntropyGradientGT}, we adapt its initial Region-of-Interest (RoI) grounding stage---a training-free entropy-gradient method---to our multi-image setting. Following the official implementation, we compute the next-token prediction entropy at the final prompt position and backpropagate it to the visual embeddings of each input image. The resulting per-token gradient magnitudes constitute a visual relevance map, which is smoothed, binarized using the authors’ thresholding strategy, and upsampled to the original image resolution. We then construct the final change masks using the same procedure as for LISA and GLaMM.

\textbf{Multi-Image Capable LVLMs.} For the ten multi-image-capable LVLM baselines \citep{Liu2023VisualIT, Li2024LLaVAOneVisionEV, An2025LLaVAOneVision15FO, Zhu2025InternVL3EA, Yang2025Qwen3TR, An2026LLaVAOneVision2TN} and Migician \citep{Li2025MigicianRT}, we instruct each model to predict one or more bounding boxes for changed regions in both input images. The model outputs each prediction on a separate line---specifying the corresponding image index and the bounding box coordinates. We then parse the predicted bounding boxes for each image and use them as prompts to SAM to generate instance masks. Finally, we take the union of all SAM-generated masks within each image to obtain the final change mask.

\textbf{Localization-Only Methods.} For DR-TANet \citep{Chen2021DRTANetDR}, we employ the default configuration described in the original paper. For C-3PO \citep{Wang2022HowTR}, we adopt the (I+A+D+E) setting. Also, we evaluate GeSCF \citep{Kim2024TowardsGS} using its default configuration. For a fair comparison, we standardize the refinement procedure of GeSCF to the shared SAM configurations described above. For AdaCLIP \citep{Cao2024AdaCLIPAC}, we use the released checkpoint trained on VisA \citep{Zou2022SPottheDifferenceSP} and ClinicDB \citep{Bernal2015WMDOVAMF}; thus, both MVTecAD and Brain AD datasets remain unseen during training---preserving the zero-shot setting. For CLIP-AD \citep{Chen2023CLIPADAL}, we adopt its training-free SDP configuration. For MetaUAS \citep{Gao2025MetaUASUA}, we use the official implementation and released checkpoints. Its input formulation---a normal prompt image paired with a query image---directly corresponds to our paired-image protocol.

\section{Further Details of Our Framework}
\label{sup:b}

\subsection{Detailed Equation of Algorithm}
\label{sup:b1}
To localize changed instances in $I_a$, we extract two bidirectional deviation maps: $\bigl(\mathbf{a}_{\mathrm{1st}}^{\ell,h}-\hat{\mathbf{a}}_{\mathrm{1st}}^{\ell,h}\bigr)$ under $(I_a,I_b)$ and $\bigl(\mathbf{a}_{\mathrm{2nd}}^{\ell,h}-\hat{\mathbf{a}}_{\mathrm{2nd}}^{\ell,h}\bigr)$ under $(I_b,I_a)$, both defined over the spatial grid of $I_a$. Here, we apply Gaussian noise to each input image at $\sigma$$=$$0.26$ or $0.38$---selected with equal probability to construct unchanged baselines. Then, to integrate the information from both attention maps and produce a spatially coherent seed mask for SAM refinement, we linearly interpolate their responses, diffuse the fused map with SAD, and then resize it to the input resolution via bilinear interpolation, as follows:
\begin{equation}
\label{sup:our_eq}
\begin{aligned}
X_i ={}& \operatorname{resize}\:\!\Bigl(\operatorname{SAD}\:\!\Bigl(
\sum_{(\ell,h)\in\mathcal{H}_k}
\Bigl[
(1-p)\bigl(\mathbf{a}_{\mathrm{1st}}^{\ell,h}
-\hat{\mathbf{a}}_{\mathrm{1st}}^{\ell,h}\bigr) \\
&\qquad
+p\bigl(\mathbf{a}_{\mathrm{2nd}}^{\ell,h}
-\hat{\mathbf{a}}_{\mathrm{2nd}}^{\ell,h}\bigr)
\Bigr]
\Bigr)\Bigr), \quad i\in\{a,b\}.
\end{aligned}
\end{equation}
where $\mathcal{H}_k$ denotes the set of top-$k$ selected attention heads. The interpolation weight assigned to each response is determined by the input slot occupied by the target frame: $(1-p)$ for the first slot and $p$ for the second slot. We select $p$ on the VL-CMU-CD training set and fix it across all datasets (see Appendix \ref{sup:b2}). Finally, we threshold $X_a$ by its mean value and take the union of SAM proposals with at least 0.65 overlap ratio with the resulting seed mask as the change mask ${M}_a$---following \citep{Kim2024TowardsGS}. Applying the same procedure to $I_b$ yields ${M}_b$, and the final pairwise change mask is their union, ${M}$$=$${M}_a\cup{M}_b$. For anomaly detection, where $I_a$ serves as the normal reference and $I_b$ as the anomalous image, we adopt ${M}_b$ as the final change mask.

\subsection{Hyperparameters}
\label{sup:b2}

Table~\ref{tab:hyperparameters} summarizes the hyperparameters for criterion 2, interpolation, and SAD. To ensure that each LVLM retains a sufficient number of attention heads satisfying our criteria, we apply the threshold $\tau$ separately for each model. Also, we set the interpolation weight $p$ independently for each model to balance attention responses obtained when the same instance occupies the first or second input position. Interestingly, the two directional responses are not always complementary (e.g., $p$$=$$0.5$); instead, the optimal interpolation weights tend to be polarized toward one direction---indicating that many LVLMs favor detecting changes from a particular input direction---consistent with previous observations on multi-image LVLMs \citep{Tian2025IdentifyingAM, Kim2026C3BenchAC}. Lastly, we apply a single SAD configuration using the ViT features of the last layer across all LVLM baselines---keeping the neighborhood size Top-$n$ and diffusion ratio $\alpha$ fixed without model- and data-specific tuning. Appendix~\ref{sup:d2} further explores how the SAD hyperparameters affect change localization performance.

\begin{table}[t]
    \renewcommand{\arraystretch}{1.0}
    \setlength{\aboverulesep}{0.5pt}
    \setlength{\belowrulesep}{0.5pt}
    \setlength{\tabcolsep}{1.5mm}
    \setlength{\belowcaptionskip}{1.0mm}
    \footnotesize
    \centering
    \caption{\textbf{Hyperparameters for criterion 2, interpolation, and SAD.}}
    \label{tab:hyperparameters}
    \vspace{-2pt}

    \begin{tabular}{@{}lccccc@{}}
        \toprule
        \multirow{2}{*}{\textbf{Methods}}
        & \multicolumn{1}{c}{\textbf{Criterion 2}}
        & \multicolumn{1}{c}{\textbf{Interpolation}}
        & \multicolumn{2}{c}{\textbf{SAD}} \\
        \cmidrule(lr){2-2} \cmidrule(lr){3-3} \cmidrule(lr){4-5}
        & Threshold $\tau$ & Weight $p$ & Top-$n$ & Ratio $\alpha$ \\
        \midrule
        LLaVA-1.5-7B          & 0.10 & 1.0 & 10 & 0.7 \\
        Qwen2-VL-7B           & 0.50 &0.5 & 10 & 0.7 \\
        LLaVA-OneVision-7B    & 0.15 &0.3 & 10 & 0.7 \\
        LLaVA-OneVision1.5-4B & 0.30&0.9 & 10 & 0.7 \\
        LLaVA-OneVision1.5-8B & 0.30&0.9 & 10 & 0.7 \\
        LLaVA-OneVision2-8B   & 0.50&0.5 & 10 & 0.7 \\
        Qwen3-VL-2B-Instruct  & 0.50 &1.0 & 10 & 0.7 \\
        Qwen3-VL-8B-Instruct  & 0.50 &1.0 & 10 & 0.7 \\
        InternVL3-8B         & 0.70&0.5 & 10 & 0.7 \\
        InternVL3-14B        & 0.50 &1.0 & 10 & 0.7 \\
        \bottomrule
    \end{tabular}
\end{table}

\subsection{Prompts}
\label{sup:b3}

We provide the prompts used for attention head filtering and LVLM inference. Their structure follows \textsc{C3-Bench} \citep{Kim2026C3BenchAC}---explicitly specifying task-relevant changes, pseudo-changes to ignore, and the required output format. For LVLM-based baselines that produce textual bounding boxes, we replace the captioning instruction, ``\texttt{Describe the visible change from Image 1 to Image 2 in one concise sentence while satisfying the following criteria:}'', with ``\texttt{For the changes that meet the following criteria, output multiple bounding boxes in both Image 1 and Image 2, one per line, as Image 1: [x1, y1, x2, y2] or Image 2: [x1, y1, x2, y2] (coordinates 0-1000). List ALL of them. If there is no change, output: none.}'' Figure~\ref{fig:prompt_vl_cmu_cd} shows the prompt used for attention head filtering on the VL-CMU-CD training set, whereas Figures~\ref{fig:prompt_sf_xl}--\ref{fig:prompt_brain_ad} provide the inference prompts for ChangeVPR, MVTecAD, and Brain AD.

\vspace{10pt}

\par\medskip

\begingroup

\begin{lstlisting}[style=paperprompt]
Describe the visible change from image 1 to image 2 in one concise sentence while satisfying the following criteria:

## Change to Detect
    - Objects that appear, disappear, move, or change on the street (e.g., vehicles, trash, signs, barriers, construction)

## No Change
    - Lighting or exposure variations
    - Viewpoint or camera shifts
    - Minor photometric or compression artifacts
    - Weather, seasonal, or shadow differences

## Tone
    - Neutral and objective

. If there is no visible change, output exactly: no change.
\end{lstlisting}

\nopagebreak[4]
\vspace{-5pt}
\captionof{figure}{\textbf{Prompt for VL-CMU-CD.}}
\label{fig:prompt_vl_cmu_cd}

\endgroup
\par\medskip
\vspace{5pt}
\begingroup

\begin{lstlisting}[style=paperprompt]
Describe the visible change from image 1 to image 2 in one concise sentence while satisfying the following criteria:

## Change to Detect
    - Movement, appearance, disappearance, or modification in the urban scene (e.g., vehicles, pedestrians, traffic lights, street signs, or roadside objects)

## No Change
    - Lighting or exposure variations
    - Viewpoint or camera shifts
    - Minor photometric or compression artifacts
    - Weather, seasonal, or shadow differences

## Tone
    - Neutral and objective

. If there is no visible change, output exactly: no change.
\end{lstlisting}

\nopagebreak[4]
\vspace{-5pt}
\captionof{figure}{\textbf{Prompt for ChangeVPR (SF-XL).}}
\label{fig:prompt_sf_xl}

\endgroup
\par\medskip
\vspace{5pt}
\begingroup

\begin{lstlisting}[style=paperprompt]
Describe the visible change from image 1 to image 2 in one concise sentence while satisfying the following criteria:

## Change to Detect
    - Objects that appear, disappear, move, or change in the suburban street scene (e.g., vehicles, bins, signs, fences, house features)

## No Change
    - Lighting or exposure variations
    - Viewpoint or camera shifts
    - Minor photometric or compression artifacts
    - Weather, seasonal, or shadow differences

## Tone
    - Neutral and objective

. If there is no visible change, output exactly: no change.
\end{lstlisting}

\nopagebreak[4]
\vspace{-5pt}
\captionof{figure}{\textbf{Prompt for ChangeVPR (St Lucia).}}
\label{fig:prompt_st_lucia}

\endgroup
\par\medskip
\vspace{5pt}
\begingroup

\begin{lstlisting}[style=paperprompt]
Describe the visible change from image 1 to image 2 in one concise sentence while satisfying the following criteria:

## Change to Detect
    - Appearance, disappearance, or modification of trains, vehicles, signs, buildings, or man-made structures along the railway

## No Change
    - Lighting or exposure variations
    - Viewpoint or camera shifts
    - Minor photometric or compression artifacts
    - Weather, seasonal, or shadow differences

## Tone
    - Neutral and objective

. If there is no visible change, output exactly: no change.
\end{lstlisting}

\nopagebreak[4]
\vspace{-5pt}
\captionof{figure}{\textbf{Prompt for ChangeVPR (Nordland).}}
\label{fig:prompt_nordland}

\endgroup
\par\medskip
\vspace{5pt}
\begingroup

\begin{lstlisting}[style=paperprompt]
Describe the visible change from image 1 to image 2 in one concise sentence while satisfying the following criteria:

## Change to Detect
    - Defects that appear on the bottle: e.g., large or small breaks, contamination
    - Any other physical damage, contamination, or abnormality on the object

## No Change
    - Lighting or exposure variations
    - Viewpoint or camera shifts
    - Natural variation between individual samples of the same product
    - Minor photometric or reflection differences

## Tone
    - Neutral and objective

. If there is no visible change, output exactly: no change.
\end{lstlisting}

\nopagebreak[4]
\vspace{-5pt}
\captionof{figure}{\textbf{Prompt for MVTecAD (bottle).}}
\label{fig:prompt_mvtec_bottle}

\endgroup
\par\medskip
\vspace{5pt}
\begingroup

\begin{lstlisting}[style=paperprompt]
Describe the visible change from image 1 to image 2 in one concise sentence while satisfying the following criteria:

## Change to Detect
    - Defects that appear on the cable cross-section: e.g., bent wires, swapped or missing cables, cut or poked insulation
    - Any other physical damage, contamination, or abnormality on the object

## No Change
    - Lighting or exposure variations
    - Viewpoint or camera shifts
    - Natural variation between individual samples of the same product
    - Minor photometric or reflection differences

## Tone
    - Neutral and objective

. If there is no visible change, output exactly: no change.
\end{lstlisting}

\nopagebreak[4]
\vspace{-5pt}
\captionof{figure}{\textbf{Prompt for MVTecAD (cable).}}
\label{fig:prompt_mvtec_cable}

\endgroup
\par\medskip
\vspace{5pt}
\begingroup

\begin{lstlisting}[style=paperprompt]
Describe the visible change from image 1 to image 2 in one concise sentence while satisfying the following criteria:

## Change to Detect
    - Defects that appear on the capsule: e.g., cracks, faulty imprints, pokes, scratches, squeezed deformation
    - Any other physical damage, contamination, or abnormality on the object

## No Change
    - Lighting or exposure variations
    - Viewpoint or camera shifts
    - Natural variation between individual samples of the same product
    - Minor photometric or reflection differences

## Tone
    - Neutral and objective

. If there is no visible change, output exactly: no change.
\end{lstlisting}

\nopagebreak[4]
\vspace{-5pt}
\captionof{figure}{\textbf{Prompt for MVTecAD (capsule).}}
\label{fig:prompt_mvtec_capsule}

\endgroup
\par\medskip
\vspace{5pt}
\begingroup

\begin{lstlisting}[style=paperprompt]
Describe the visible change from image 1 to image 2 in one concise sentence while satisfying the following criteria:

## Change to Detect
    - Defects that appear on the carpet: e.g., color patches, cuts, holes, metal contamination, thread damage
    - Any other physical damage, contamination, or abnormality on the object

## No Change
    - Lighting or exposure variations
    - Viewpoint or camera shifts
    - Natural variation between individual samples of the same product
    - Minor photometric or reflection differences

## Tone
    - Neutral and objective

. If there is no visible change, output exactly: no change.
\end{lstlisting}

\nopagebreak[4]
\vspace{-5pt}
\captionof{figure}{\textbf{Prompt for MVTecAD (carpet).}}
\label{fig:prompt_mvtec_carpet}

\endgroup
\par\medskip
\vspace{5pt}
\begingroup

\begin{lstlisting}[style=paperprompt]
Describe the visible change from image 1 to image 2 in one concise sentence while satisfying the following criteria:

## Change to Detect
    - Defects that appear on the metal grid: e.g., bent or broken segments, glue marks, metal contamination, thread anomalies
    - Any other physical damage, contamination, or abnormality on the object

## No Change
    - Lighting or exposure variations
    - Viewpoint or camera shifts
    - Natural variation between individual samples of the same product
    - Minor photometric or reflection differences

## Tone
    - Neutral and objective

. If there is no visible change, output exactly: no change.
\end{lstlisting}

\nopagebreak[4]
\vspace{-5pt}
\captionof{figure}{\textbf{Prompt for MVTecAD (grid).}}
\label{fig:prompt_mvtec_grid}

\endgroup
\par\medskip
\vspace{5pt}
\begingroup

\begin{lstlisting}[style=paperprompt]
Describe the visible change from image 1 to image 2 in one concise sentence while satisfying the following criteria:

## Change to Detect
    - Defects that appear on the hazelnut: e.g., cracks, cuts, holes, print marks
    - Any other physical damage, contamination, or abnormality on the object

## No Change
    - Lighting or exposure variations
    - Viewpoint or camera shifts
    - Natural variation between individual samples of the same product
    - Minor photometric or reflection differences

## Tone
    - Neutral and objective

. If there is no visible change, output exactly: no change.
\end{lstlisting}

\nopagebreak[4]
\vspace{-5pt}
\captionof{figure}{\textbf{Prompt for MVTecAD (hazelnut).}}
\label{fig:prompt_mvtec_hazelnut}

\endgroup
\par\medskip
\vspace{5pt}
\begingroup

\begin{lstlisting}[style=paperprompt]
Describe the visible change from image 1 to image 2 in one concise sentence while satisfying the following criteria:

## Change to Detect
    - Defects that appear on the leather surface: e.g., color patches, cuts, folds, glue marks, pokes
    - Any other physical damage, contamination, or abnormality on the object

## No Change
    - Lighting or exposure variations
    - Viewpoint or camera shifts
    - Natural variation between individual samples of the same product
    - Minor photometric or reflection differences

## Tone
    - Neutral and objective

. If there is no visible change, output exactly: no change.
\end{lstlisting}

\nopagebreak[4]
\vspace{-5pt}
\captionof{figure}{\textbf{Prompt for MVTecAD (leather).}}
\label{fig:prompt_mvtec_leather}

\endgroup
\par\medskip
\vspace{5pt}
\begingroup

\begin{lstlisting}[style=paperprompt]
Describe the visible change from image 1 to image 2 in one concise sentence while satisfying the following criteria:

## Change to Detect
    - Defects that appear on the metal nut: e.g., bent threads, discoloration, flipped orientation, scratches
    - Any other physical damage, contamination, or abnormality on the object

## No Change
    - Lighting or exposure variations
    - Viewpoint or camera shifts
    - Natural variation between individual samples of the same product
    - Minor photometric or reflection differences

## Tone
    - Neutral and objective

. If there is no visible change, output exactly: no change.
\end{lstlisting}

\nopagebreak[4]
\vspace{-5pt}
\captionof{figure}{\textbf{Prompt for MVTecAD (metal\_nut).}}
\label{fig:prompt_mvtec_metal_nut}

\endgroup
\par\medskip
\vspace{5pt}
\begingroup

\begin{lstlisting}[style=paperprompt]
Describe the visible change from image 1 to image 2 in one concise sentence while satisfying the following criteria:

## Change to Detect
    - Defects that appear on the pill: e.g., color anomalies, contamination, cracks, faulty imprints, wrong pill type, scratches
    - Any other physical damage, contamination, or abnormality on the object

## No Change
    - Lighting or exposure variations
    - Viewpoint or camera shifts
    - Natural variation between individual samples of the same product
    - Minor photometric or reflection differences

## Tone
    - Neutral and objective

. If there is no visible change, output exactly: no change.
\end{lstlisting}

\nopagebreak[4]
\vspace{-5pt}
\captionof{figure}{\textbf{Prompt for MVTecAD (pill).}}
\label{fig:prompt_mvtec_pill}

\endgroup
\par\medskip
\vspace{5pt}
\begingroup

\begin{lstlisting}[style=paperprompt]
Describe the visible change from image 1 to image 2 in one concise sentence while satisfying the following criteria:

## Change to Detect
    - Defects that appear on the screw: e.g., manipulated tip, scratched head or neck, damaged threads
    - Any other physical damage, contamination, or abnormality on the object

## No Change
    - Lighting or exposure variations
    - Viewpoint or camera shifts
    - Natural variation between individual samples of the same product
    - Minor photometric or reflection differences

## Tone
    - Neutral and objective

. If there is no visible change, output exactly: no change.
\end{lstlisting}

\nopagebreak[4]
\vspace{-5pt}
\captionof{figure}{\textbf{Prompt for MVTecAD (screw).}}
\label{fig:prompt_mvtec_screw}

\endgroup
\par\medskip
\vspace{5pt}
\begingroup

\begin{lstlisting}[style=paperprompt]
Describe the visible change from image 1 to image 2 in one concise sentence while satisfying the following criteria:

## Change to Detect
    - Defects that appear on the tile: e.g., cracks, glue strips, gray strokes, oil stains, rough areas
    - Any other physical damage, contamination, or abnormality on the object

## No Change
    - Lighting or exposure variations
    - Viewpoint or camera shifts
    - Natural variation between individual samples of the same product
    - Minor photometric or reflection differences

## Tone
    - Neutral and objective

. If there is no visible change, output exactly: no change.
\end{lstlisting}

\nopagebreak[4]
\vspace{-5pt}
\captionof{figure}{\textbf{Prompt for MVTecAD (tile).}}
\label{fig:prompt_mvtec_tile}

\endgroup
\par\medskip
\vspace{5pt}
\begingroup

\begin{lstlisting}[style=paperprompt]
Describe the visible change from image 1 to image 2 in one concise sentence while satisfying the following criteria:

## Change to Detect
    - Defects that appear on the toothbrush: e.g., broken, bent, missing, or contaminated bristles
    - Any other physical damage, contamination, or abnormality on the object

## No Change
    - Lighting or exposure variations
    - Viewpoint or camera shifts
    - Natural variation between individual samples of the same product
    - Minor photometric or reflection differences

## Tone
    - Neutral and objective

. If there is no visible change, output exactly: no change.
\end{lstlisting}

\nopagebreak[4]
\vspace{-5pt}
\captionof{figure}{\textbf{Prompt for MVTecAD (toothbrush).}}
\label{fig:prompt_mvtec_toothbrush}

\endgroup
\par\medskip
\vspace{5pt}
\begingroup

\begin{lstlisting}[style=paperprompt]
Describe the visible change from image 1 to image 2 in one concise sentence while satisfying the following criteria:

## Change to Detect
    - Defects that appear on the transistor: e.g., bent or cut leads, damaged case, misplaced component
    - Any other physical damage, contamination, or abnormality on the object

## No Change
    - Lighting or exposure variations
    - Viewpoint or camera shifts
    - Natural variation between individual samples of the same product
    - Minor photometric or reflection differences

## Tone
    - Neutral and objective

. If there is no visible change, output exactly: no change.
\end{lstlisting}

\nopagebreak[4]
\vspace{-5pt}
\captionof{figure}{\textbf{Prompt for MVTecAD (transistor).}}
\label{fig:prompt_mvtec_transistor}

\endgroup
\par\medskip
\vspace{5pt}
\begingroup

\begin{lstlisting}[style=paperprompt]
Describe the visible change from image 1 to image 2 in one concise sentence while satisfying the following criteria:

## Change to Detect
    - Defects that appear on the wood surface: e.g., color patches, holes, liquid stains, scratches
    - Any other physical damage, contamination, or abnormality on the object

## No Change
    - Lighting or exposure variations
    - Viewpoint or camera shifts
    - Natural variation between individual samples of the same product
    - Minor photometric or reflection differences

## Tone
    - Neutral and objective

. If there is no visible change, output exactly: no change.
\end{lstlisting}

\nopagebreak[4]
\vspace{-5pt}
\captionof{figure}{\textbf{Prompt for MVTecAD (wood).}}
\label{fig:prompt_mvtec_wood}

\endgroup
\par\medskip
\vspace{5pt}
\begingroup

\begin{lstlisting}[style=paperprompt]
Describe the visible change from image 1 to image 2 in one concise sentence while satisfying the following criteria:

## Change to Detect
    - Defects that appear on the zipper: e.g., broken, split, or squeezed teeth, frayed fabric, rough surface
    - Any other physical damage, contamination, or abnormality on the object

## No Change
    - Lighting or exposure variations
    - Viewpoint or camera shifts
    - Natural variation between individual samples of the same product
    - Minor photometric or reflection differences

## Tone
    - Neutral and objective

. If there is no visible change, output exactly: no change.
\end{lstlisting}

\nopagebreak[4]
\vspace{-5pt}
\captionof{figure}{\textbf{Prompt for MVTecAD (zipper).}}
\label{fig:prompt_mvtec_zipper}

\endgroup
\par\medskip
\vspace{5pt}
\begingroup

\begin{lstlisting}[style=paperprompt]
Describe the visible change from image 1 to image 2 in one concise sentence while satisfying the following criteria:

## Change to Detect
    - Brain lesions or abnormal tissue that appear in the second image: e.g., tumors, edema, hemorrhage, or other focal abnormalities
    - Any other pathological change in brain tissue appearance or structure

## No Change
    - Intensity, contrast, or acquisition differences between scans
    - Slice position or head orientation shifts
    - Natural anatomical variation between individual subjects
    - Minor noise or reconstruction artifacts

## Tone
    - Neutral and objective

. If there is no visible change, output exactly: no change.

\end{lstlisting}

\nopagebreak[4]
\vspace{-5pt}
\captionof{figure}{\textbf{Prompt for Brain AD.}}
\label{fig:prompt_brain_ad}

\endgroup
\par\medskip

\section{Further Analysis}
\label{sup:c}

\subsection{Generality of the Head Filtering Criteria}
\label{sup:c2}

\begin{wraptable}{r}{0.55\textwidth}
\vspace{-0.58cm}

\setlength{\aboverulesep}{0.5pt}
\setlength{\belowrulesep}{0.5pt}
\setlength{\tabcolsep}{0.8mm}
\setlength{\belowcaptionskip}{1.0mm}
\centering


\caption{\textbf{Generality of attention head filtering criteria and the number of retained heads.} We measure the absolute Pearson correlation coefficient, $|r|$, between the criterion-induced rank and the GT attention mass.}
\label{tab8}
\vspace{-0.5em}

\resizebox{\linewidth}{!}{%
\begin{tabular}{
    >{\raggedright\arraybackslash}p{3.7cm}
    >{\centering\arraybackslash}p{2cm}
    >{\centering\arraybackslash}p{2cm}
    >{\centering\arraybackslash}p{1.7cm}
}
\toprule

\textbf{Methods} &\textbf{Criterion 1}
& \textbf{Criterion 2} 
& \textbf{\# Heads}\\
\midrule
LLaVA-1.5-7B & 0.47 & 0.16 & 13 (1.3\%)\\
Qwen2-VL-7B & 0.69 & 0.72 & 62 (7.9\%)\\
LLaVA-OneVision-7B & 0.56 & 0.69  & 62 (7.9\%)\\
LLaVA-OneVision1.5-4B & 0.65 & 0.77  & 12 (1.0\%)\\
LLaVA-OneVision1.5-8B & 0.66 & 0.93 & 8 (0.7\%)\\
LLaVA-OneVision2-8B & 0.76 & 0.88  & 10 (0.9\%)\\
Qwen3-VL-2B-Instruct & 0.70 & 0.76 & 25 (5.6\%)\\
Qwen3-VL-8B-Instruct & 0.64 & 0.94  & 7 (0.6\%)\\
InternVL3-8B & 0.61 & 0.78  & 21 (2.7\%)\\
InternVL3-14B & 0.63 & 0.78  & 33 (1.7\%)\\

\bottomrule
\vspace{-0.5cm}
\end{tabular}%
}
\end{wraptable}

In Section~\ref{sec4.2} of the main paper, we demonstrated that our two principled criteria identify attention heads whose spatial responses align with ground-truth change masks in InternVL3-14B~\citep{Zhu2025InternVL3EA}. We extend this analysis to other LVLMs (see Table~\ref{tab8}). Across all evaluated multi-image-capable LVLMs, head rankings based on criterion~1 alone exhibit a modest Pearson correlation with attention mass within ground-truth change regions. This correlation becomes substantially stronger after filtering with criterion~2---reaching values close to or above $0.7$ among the retained heads. This improvement underscores the role of attention spatial consistency in distinguishing change-informative heads. Moreover, only a small fraction of heads satisfy both criteria---allowing our selection process to isolate a sparse set with reliable spatial evidence of change. The sole exception is LLaVA-1.5-7B \citep{Liu2023VisualIT}, which does not exhibit the same trend. We argue that this difference may stem from its single-image training regime, which may constrain the emergence of heads with consistent cross-image comparison signals.

\subsection{Generality of the Head Filtering Dataset}
\label{sup:dataset}

\begin{figure}[!t]
    \centering
    \includegraphics[width=0.85\textwidth]{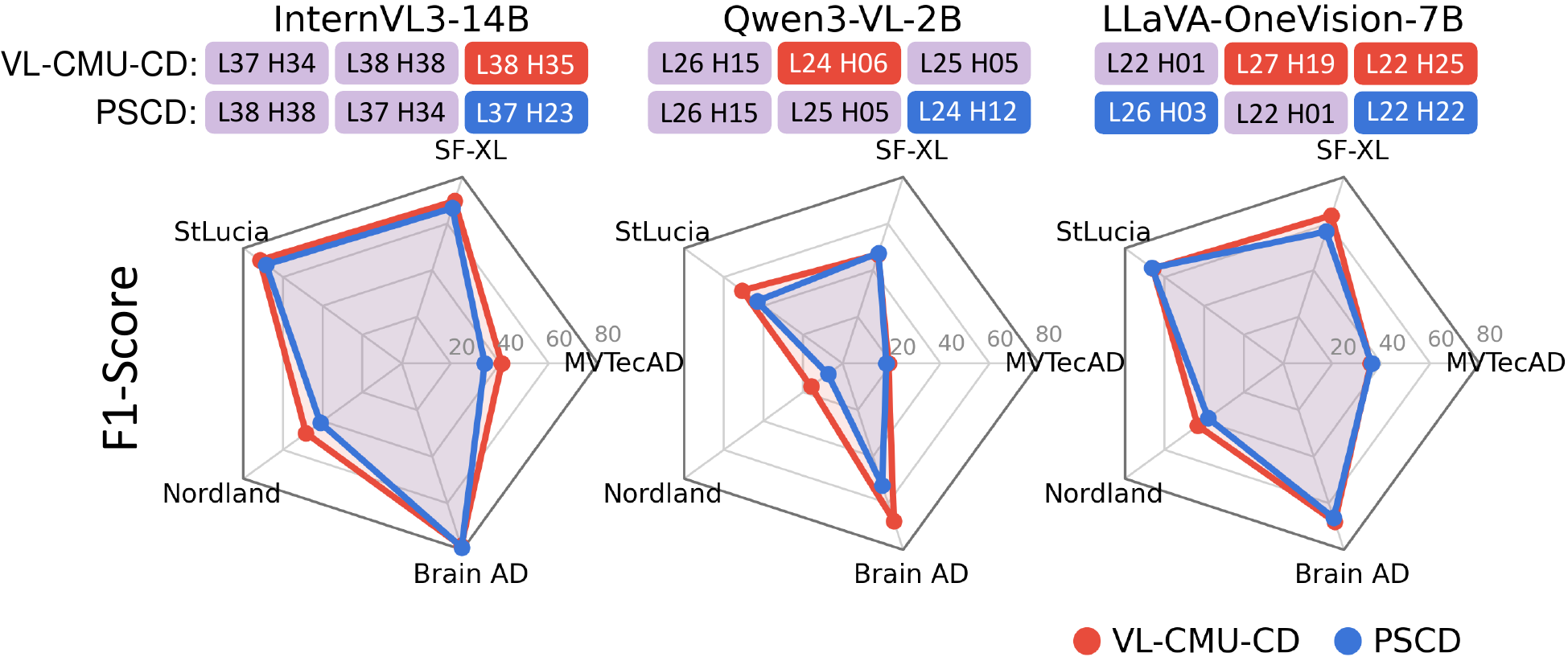}
    \caption{\textbf{Generality of the head filtering dataset.} We illustrate the top-3 attention heads in each layer when the filtering criteria are computed on VL-CMU-CD \citep{Alcantarilla2016StreetviewCD} and PSCD \citep{Sakurada2018WeaklySS} datasets. Heads shared across datasets are marked with \purhl{purple boxes}.}
    \label{sup:head_data}
\end{figure}


For all results in the main paper, we select attention heads for each LVLM using the VL-CMU-CD training set and keep them fixed across all evaluation scenarios. We leverage VL-CMU-CD because changed instances appear in only one image per pair, reducing potential effects arising from changes present in both images. Furthermore, its substantial seasonal variations introduce challenging pseudo-changes---encouraging the selection of heads that respond to genuine changes rather than superficial appearance variations. Interestingly, the selected heads generalize well even to anomaly detection. To further assess robustness to the head filtering dataset, we repeat the same procedure on PSCD \citep{Sakurada2018WeaklySS}. As illustrated in Figure \ref{sup:head_data}, PSCD-based selection yields comparable performance, although VL-CMU-CD-based selection exhibits a slight advantage. Importantly, both datasets display common high-ranking heads within their top-3 filtering results. This agreement in head selection---together with their consistent localization performance---supports the generality of our head filtering strategy to the choice of datasets.

Furthermore, we leverage VisA \citep{Zou2022SPottheDifferenceSP} (industrial anomalies) and RESC \citep{Bao2023BMADBF} (retinal anomalies) to investigate whether domain-specific head-filtering datasets could improve performance in the corresponding domains. As described in Table \ref{sup:rebut_filtering_head}, VL-CMU-CD yields the best performance across all five datasets. Notably, despite their closer domain match, VisA and RESC do not improve performance on MVTecAD and Brain AD, respectively. These results suggest that domain similarity does not necessarily translate into improved change localization performance. One possible explanation is that change-informative heads capture the general concept of \textit{difference} rather than responding only to domain-specific changes. We hypothesize that VL-CMU-CD or PSCD provides a clearer signal for identifying these heads—potentially because its natural images are more familiar to the LVLM.

\begin{table}[t]
\centering

\setlength{\aboverulesep}{0.5pt}
\setlength{\belowrulesep}{0.5pt}
\setlength{\tabcolsep}{0.8mm}
\setlength{\belowcaptionskip}{1.0mm}

\caption{\textbf{Performance comparison depending on domain-specific head filtering dataset on InternVL3-14B.}}
\label{sup:rebut_filtering_head}

\resizebox{0.7\linewidth}{!}{%
\begin{tabular}{
    >{\raggedright\arraybackslash}p{3cm}
    >{\centering\arraybackslash}p{1.2cm}
    >{\centering\arraybackslash}p{1.4cm}
    >{\centering\arraybackslash}p{1.5cm}
    >{\centering\arraybackslash}p{1.7cm}
    >{\centering\arraybackslash}p{1.7cm}
}
\toprule
\textbf{Filtering dataset} & \textbf{SF-XL}
& \textbf{St Lucia}
& \textbf{Nordland}
& \textbf{MVTecAD}
& \textbf{Brain AD} \\
\midrule

VisA & 45.7 & 58.5 & 26.1 & 29.1 & 68.0 \\
RESC & 50.6 & 57.5 & 27.9 & 30.9 & 34.1 \\
\rowcolor{violet!10}
VL-CMU-CD & \textcolor{blue}{69.7}
     & \textcolor{blue}{71.7}
     & \textcolor{blue}{48.4}
     & \textcolor{blue}{40.8}
     & \textcolor{blue}{78.3} \\

\bottomrule
\end{tabular}%
}
\end{table}

\clearpage

\subsection{Further Comparison with LocalizationHeads}
\label{sup:c4}

\begin{wrapfigure}{r}{0.65\textwidth}
    \vspace{-0.5cm}
    \centering
    \includegraphics[width=\linewidth]{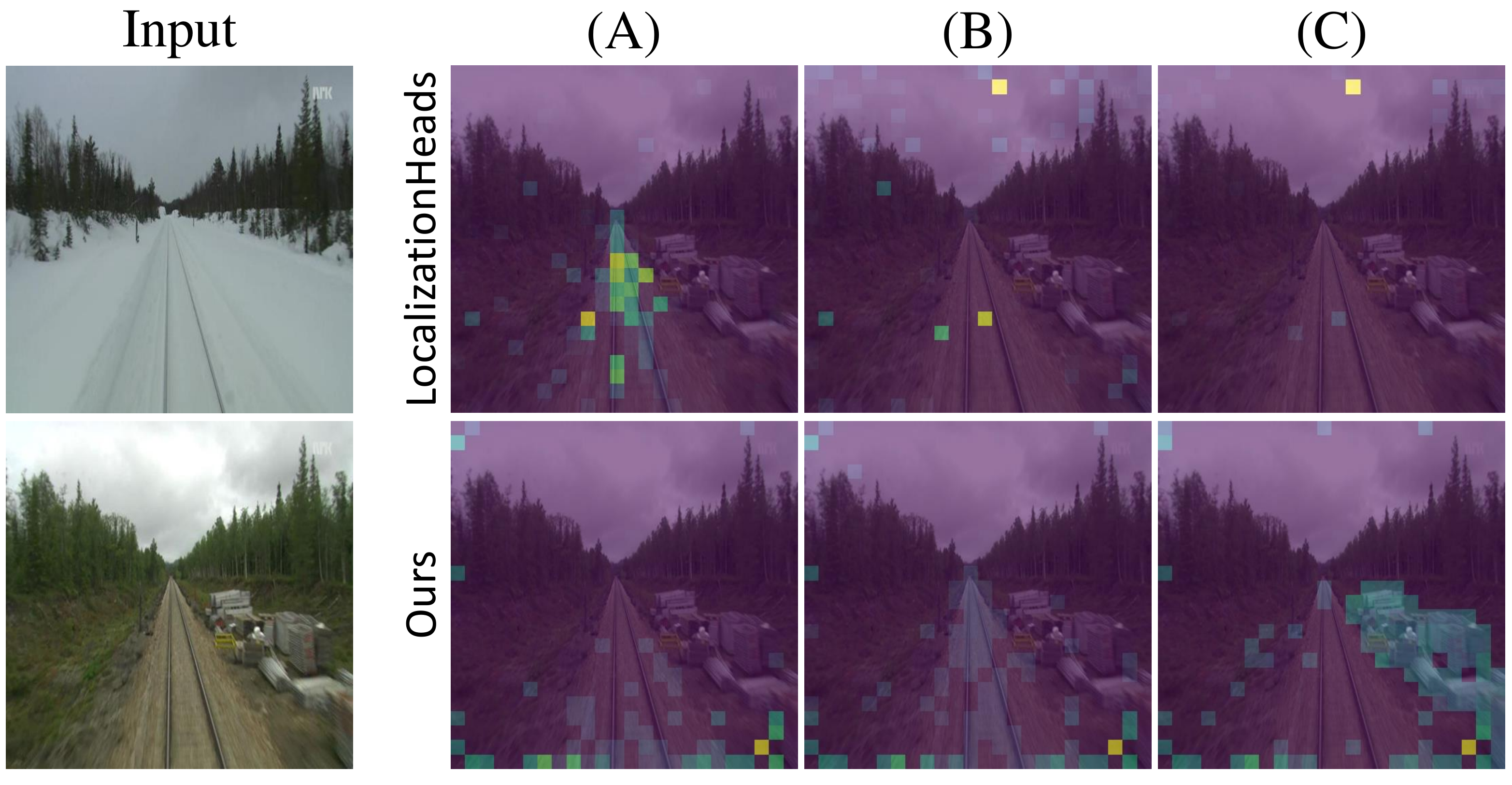} 
    \vspace{-0.6cm}
    \caption{\textbf{Comparison between LocalizationHeads and change-informative heads.} We aggregate the top-3 attention heads of each protocol in LLaVA-1.5-7B: L14 H24, L14 H26, and L14 H29 for LocalizationHeads, and L20 H5, L23 H31, and L22 H19 for our method. Labels (A)--(C) denote the prompts ``\textit{the railway track.}'', ``\textit{describe the change.}'', and ``\textit{describe the change that satisfies the} {\fontsize{7.5pt}{9pt}\selectfont\hly{\texttt{\textbf{[context]}}}}.'', respectively.}
    \vspace{-0.2cm}
    \label{sup:loc_compare_ours}
\end{wrapfigure}

Figure~\ref{sup:loc_compare_ours} compares the attention heads filtered by our criteria with those selected by LocalizationHeads \citep{Kang2025YourLV}. In particular, heads selected by the LocalizationHeads are responsive to explicit referring expressions---such as ``\textit{the railway track.}''---but struggle to localize the relevant change when prompted to compare the two images. In contrast, our selected change-informative heads expose spatial evidence associated with the underlying change. Their responses are further shaped by prompt semantics: under the context-aware prompt, they attend to changes relevant to the task definition---whereas under the generic prompt ``\textit{describe the change.}'', they tend to highlight snow on the railway tracks---a visible difference that is excluded as a pseudo-change by the contextual prompt. These results demonstrate complementary roles for head selection and prompt semantics: selecting change-informative heads provides reliable paths for relational evidence, and contextual prompts offer trustworthy signals toward task-relevant differences.


\begin{wraptable}{r}{0.65\textwidth}
\vspace{-0.1cm}

\setlength{\aboverulesep}{0.5pt}
\setlength{\belowrulesep}{0.5pt}
\setlength{\tabcolsep}{0.8mm}
\setlength{\belowcaptionskip}{1.0mm}
\centering


\caption{\textbf{Performance comparison depending on head filtering criteria on InternVL3-14B.}}
\label{sup:criteria_comp}
\vspace{-0.5em}

\resizebox{\linewidth}{!}{%
\begin{tabular}{
                >{\raggedright\arraybackslash}p{2.6cm}
                >{\centering\arraybackslash}p{1.2cm}
                >{\centering\arraybackslash}p{1.4cm}
                >{\centering\arraybackslash}p{1.5cm}
                >{\centering\arraybackslash}p{1.7cm}
                >{\centering\arraybackslash}p{1.7cm}
}
\toprule

\textbf{Criteria} &\textbf{SF-XL}
& \textbf{St Lucia} 
& \textbf{Nordland} 
& \textbf{MVTecAD} 
& \textbf{Brain AD} \\
\midrule

LocalizationHeads & 29.7 & 23.3 & 12.2 & 17.1 & 32.8 \\
\rowcolor{violet!10} Ours & \textcolor{blue}{69.7}
                & \textcolor{blue}{71.7}
                & \textcolor{blue}{48.4}
                & \textcolor{blue}{40.8} & \textcolor{blue}{78.3} \\

\bottomrule
\vspace{-0.5cm}
\end{tabular}%
}
\vspace{-0.3cm}
\end{wraptable}

We further evaluate the effectiveness of our head-filtering criteria by directly replacing attention sum deviation with attention sum and attention spatial consistency with selection frequency \citep{Kang2025YourLV}, while keeping the rest of the framework unchanged. As shown in Table~\ref{sup:criteria_comp}, performance degrades across all settings. Consistent with the preceding analysis, these results suggest that criteria designed for single-image text-referred localization do not generalize to change localization across two images with a contextual prompt, underscoring the importance of our criteria design for identifying change-informative heads.

\subsection{Latency Analysis}
\label{sup:c5}

\begin{wraptable}{r}{0.55\textwidth}
\vspace{-0.65cm}

\setlength{\aboverulesep}{0.5pt}
\setlength{\belowrulesep}{0.5pt}
\setlength{\tabcolsep}{0.8mm}
\setlength{\belowcaptionskip}{1.0mm}
\centering


\caption{\textbf{Latency analysis (s)}. We report the averaged per-sample latency measured on ChangeVPR.}
\label{sup:latency}
\vspace{-0.25cm}

\resizebox{\linewidth}{!}{%
\begin{tabular}{
    >{\raggedright\arraybackslash}p{3.2cm}
    >{\centering\arraybackslash}p{3cm}
    >{\centering\arraybackslash}p{1cm}
    >{\centering\arraybackslash}p{1cm}
}
\toprule

\multirow{2.2}{*}{\textbf{Methods}} & \multicolumn{2}{c}{\textbf{Component}} & \multirow{2.2}{*}{\textbf{Total}}\\
\cmidrule(lr){2-3}
& Seed Generation & SAM & \\
\midrule
GeSCF & 0.91 & 1.94 & 2.85  \\
\rowcolor{violet!10} Ours (InternVL3-14B) & 0.30 & 1.94  & 2.24 \\

\bottomrule
\vspace{-0.5cm}
\end{tabular}%
}
\par
\vspace{-0.15cm}

\caption{\textbf{Seed generation latency (s).}}
\label{tab9}
\vspace{-0.3cm}
\resizebox{\linewidth}{!}{%
\begin{tabular}{
    >{\centering\arraybackslash}p{5cm}
    >{\centering\arraybackslash}p{3.5cm}
}
\toprule
\textbf{Bidirectional Deviation maps} & \textbf{SAD}  \\
\midrule
\rowcolor{violet!10} 0.22   & 0.08  \\
\bottomrule
\end{tabular}%
}
\vspace{-0.6cm}
\end{wraptable}

Tables~\ref{sup:latency} and~\ref{tab9} compare inference latency with GeSCF \citep{Kim2024TowardsGS} and detail the cost of seed generation on ChangeVPR. With the same SAM refinement configuration, our method reduces seed generation latency from 0.91 s to 0.30 s and total latency from 2.85 s to 2.24 s. Our seed generation requires only 0.22 s for extracting bidirectional deviation maps and 0.08 s for the SAD algorithm (for both input images).

\subsection{Temporal Consistency}
\label{sup:d3}

Our final change mask is commutative by construction under deterministic inference. For each image pair, our method evaluates both input orders, $(I_a, I_b)$ and $(I_b, I_a)$. Therefore, reversing the input pair does not change the set of image orders evaluated by the framework. In Equation~\ref{sup:our_eq}, each image is associated with the same attention deviations when it appears in the first and second input slots, weighted by $(1-p)$ and $p$, respectively. Reversing the input order thus only swaps the labels of the two images. With a fixed head set $\mathcal{H}_k$, identical photometric perturbation, and a fixed interpolation weight $p$, the resulting maps satisfy:
\begin{equation}
f(X_a, X_b) = f(X_b, X_a).
\end{equation}
The subsequent mean-thresholding and SAM refinement are also equivariant to this exchange, yielding:
\begin{equation}
g(M_a, M_b) = g(M_b, M_a).
\end{equation}
Consequently, as in GeSCF, the final change mask is invariant to the input order---demonstrating complete Temporal Consistency \citep{Kim2024TowardsGS}:
\begin{equation}
M = M_a \cup M_b = M_b \cup M_a.
\end{equation}
Note that Temporal Consistency \citep{Kim2024TowardsGS} assumes approximately aligned image pairs. When viewpoints differ, ground-truth masks are defined separately for each input image---as in RSCD \citep{Lin2024RobustSC}.

\begin{table}[t]
\centering

\setlength{\aboverulesep}{0.5pt}
\setlength{\belowrulesep}{0.5pt}
\setlength{\tabcolsep}{0.8mm}
\setlength{\belowcaptionskip}{1.0mm}

\caption{\textbf{Comparison of the signed sum and the L1 and L2 norms for Criterion 1.}}
\label{tab:cancellation}

\resizebox{0.8\columnwidth}{!}{%
\begin{tabular}{lccc}
\toprule
\textbf{Results}
& \textbf{Signed Sum}
& \textbf{L1 Norm}
& \textbf{L2 Norm} \\
\midrule

Cancellation-affected heads after Criterion 1
& 1/74 & 15/79 & 15/79 \\

Cancellation-affected heads after Criterion 2
& 0/33 & 0/23 & 0/26 \\

GT alignment
& 0.78 & 0.77 & 0.78 \\

Selected top-3 heads
& L37H34, L38H38, L38H35 & Same & Same \\

F1-Score
& 61.8 & Same & Same \\

\bottomrule
\end{tabular}%
}
\end{table}

\subsection{Further Analysis of Attention Sum Deviation}
\label{sup:further_dev}

Here, we compare our attention sum deviation (signed sum) with the L1
and L2 norms of the deviation map. The signed sum allows positive and
negative deviations to cancel, potentially assigning a small score to a
head with large deviations of both signs. To examine this effect, we
compute the cancellation ratio (CR) as one minus the ratio of the
magnitude of the mean signed sum to the mean unsigned deviation
magnitude. We consider attention heads with a CR greater than 0.5 to be affected by cancellation. As shown in Table~\ref{tab:cancellation}, the L1 and L2 norms include 15 and 11 cancellation-affected heads among the Criterion 1 candidates, respectively, whereas the signed sum includes only one. However, none of these heads pass Criterion 2. Moreover, all three variants produce similar ground-truth alignment scores, select the same top-three heads, and achieve identical localization performance. These results indicate that,
although the L1 and L2 norms retain heads whose deviations cancel under
the signed sum, the spatial consistency requirement in Criterion 2
filters them out, serving as an additional safeguard for robust change localization.

\begin{table}[t]
\centering

\setlength{\aboverulesep}{0.5pt}
\setlength{\belowrulesep}{0.5pt}
\setlength{\tabcolsep}{0.8mm}
\setlength{\belowcaptionskip}{1.0mm}

\caption{\textbf{Effect of anomaly prompt specificity on localization performance.}}
\label{tab:anomaly_prompts}

\resizebox{0.37\columnwidth}{!}{%
\begin{tabular}{lcc}
\toprule
\textbf{Prompt type}
& \textbf{MVTecAD}
& \textbf{Brain AD} \\
\midrule

Fully Generic
& $18.8 \pm 0.7$
& $23.8 \pm 2.7$ \\

Generic Anomaly
& $33.0 \pm 0.3$
& $77.0 \pm 0.9$ \\

Category-Aware
& $39.7 \pm 0.4$
& $\mathbf{77.6 \pm 1.5}$ \\

Defect-Aware
& $\mathbf{40.7 \pm 0.3}$
& $77.3 \pm 1.8$ \\

\bottomrule
\end{tabular}%
}
\end{table}

\subsection{Further Analysis of Prompt Specificity}
\label{sup:further_prompt}

We evaluate four prompt types with varying levels of anomaly-related
information. As illustrated in Table~\ref{tab:anomaly_prompts}, adding general anomaly information substantially improves the F1-Score on both datasets (e.g., ``\textit{describe the visible abnormality from image 1 to image 2 in one concise sentence}''). Category information further improves performance on MVTecAD but has a smaller effect on Brain AD. Lastly, providing specific defect information yields only marginal changes. These results demonstrate that our framework does not require extensive prior knowledge of the target domain or benchmark---supporting its practical applicability.
\clearpage

\section{Further Experimental Results}
\label{sup:d}

\subsection{Further Ablation Study}
\label{sup:d2}

\begin{wrapfigure}{r}{0.63\textwidth}
    \vspace{-0.5cm}
    \centering
    \includegraphics[width=\linewidth]{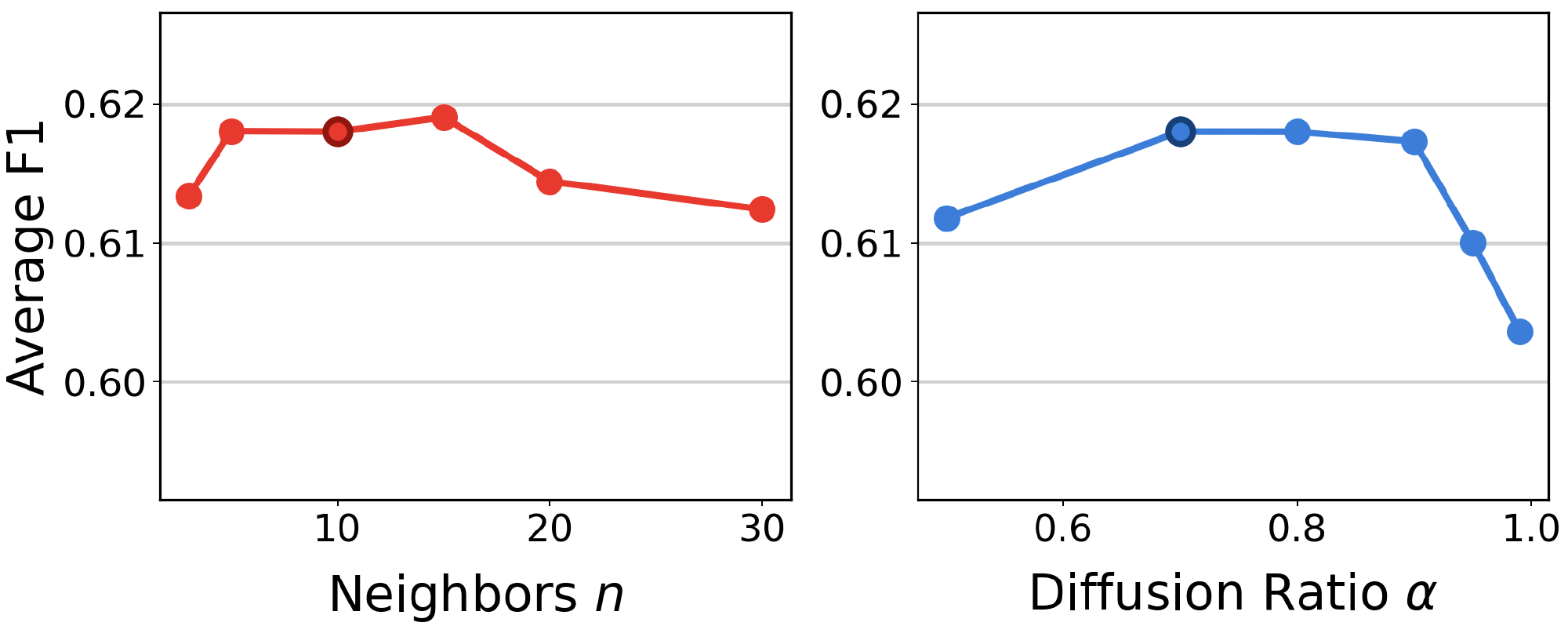} 
    \vspace{-0.6cm}
    \caption{\textbf{Ablation study on SAD hyperparameters}. We measure the average results of InternVL3-14B across ChangeVPR, MVTecAD, and Brain AD. The default configuration is highlighted with a border.}
    \vspace{-0.2cm}
    \label{sup:SAD_ABL}
\end{wrapfigure}

\textbf{Effect of SAD Hyperparameters.} Figure~\ref{sup:SAD_ABL} reports localization performance under different neighborhood sizes $n$ and diffusion ratios $\alpha$. Overall, performance remains stable across moderate settings but degrades when either hyperparameter becomes too large. While an appropriate size of $n$ can help propagate the change signal across different patches of the changed instance, an overly large $n$ may spread the signal to other semantically related instances (but unchanged) in the scene---introducing false-positive responses. Similarly, while a moderate $\alpha$ expands the seed's spatial support through feature affinities while preserving its localization focus, an excessively large $\alpha$ can create long-range propagation paths and weaken the direct potential of the change-informative seed.

\begin{wraptable}{r}{0.5\textwidth}
\vspace{-0.5cm}

\setlength{\aboverulesep}{0.5pt}
\setlength{\belowrulesep}{0.5pt}
\setlength{\tabcolsep}{0.8mm}
\setlength{\belowcaptionskip}{1.0mm}
\centering


\caption{\textbf{Ablation study on photometric perturbation}. We report the average F1-Score across all datasets on InternVL3-14B. No. \textcolor{gray}{4} represents the default configuration.}
\label{tab11}
\vspace{-0.2cm}


\resizebox{\linewidth}{!}{%
\begin{tabular}{
    >{\raggedright\arraybackslash}p{0.5cm}
    >{\centering\arraybackslash}p{2.5cm}
    >{\centering\arraybackslash}p{2.5cm}
    >{\centering\arraybackslash}p{2cm}
}
\toprule

\multirow{2}{*}{\textbf{No.}} & \multicolumn{2}{c}{\textbf{Perturbation}} & \multirow{2}{*}{\textbf{F1-Score}} \\
\cmidrule(lr){2-3}
& Head Filtering & Inference &  \\
\midrule
\textcolor{gray}{1}& & & 60.9 \\
\textcolor{gray}{2}&\checkmark & & 61.6 \\
\textcolor{gray}{3} & & \checkmark & 61.4 \\
\rowcolor{violet!10} \textcolor{gray}{4} &\checkmark & \checkmark & \textcolor{blue}{61.8}  \\

\bottomrule
\vspace{-0.6cm}
\end{tabular}%
}
\vspace{-0.5cm}
\end{wraptable}

\textbf{Effect of Photometric Perturbation.} To further investigate the role of the unchanged self-augmented baseline in Section~\ref{sec4.1} applied for criterion~1, we replace the self-augmented pairs with identical image pairs independently during head filtering and inference\footnote{We apply Gaussian noise following the ImageNet-C configurations~\citep{Hendrycks2019BenchmarkingNN}, selecting severity level 4 or 5 with equal probability, corresponding to standard deviations of 0.26 and 0.38, respectively.}. Table~\ref{tab11} demonstrates that photometric perturbations improve performance when applied during either head filtering or the inference step, with best results obtained when used at both stages. These findings indicate that exposing the unchanged baseline to pseudo-changes provides a more informative reference than simply duplicating the image---helping identify heads responsive to genuine changes and isolate change-relevant attention cues for prediction.

\begin{table}[H]
\centering

\setlength{\aboverulesep}{0.5pt}
\setlength{\belowrulesep}{0.5pt}
\setlength{\tabcolsep}{0.8mm}
\setlength{\belowcaptionskip}{1.0mm}

\caption{\textbf{Effect of perturbations during head filtering
and inference on InternVL3-14B.}}
\label{tab:perturbation_robustness}
\vspace{-0.2cm}

\resizebox{\columnwidth}{!}{%
\begin{tabular}{lccccc}
\toprule
\textbf{Results}
& \textbf{None}
& \textbf{Gaussian noise}
& \textbf{Brightness \& contrast}
& \textbf{Snow}
& \textbf{Crop \& resize} \\
\midrule

Selected top-3 heads
& \makecell{L37H34, L38H38 \\ L38H32}
& \makecell{L37H34, L38H38 \\ L38H35}
& \makecell{L38H38, L37H34 \\ L38H35}
& \makecell{L38H32, L36H21 \\ L38H35}
& \makecell{L37H34, L38H38 \\ L38H35} \\

\midrule

F1-Score (head filtering only)
& 60.9 & 61.6 & 61.6 & 52.2 & 61.6 \\

F1-Score (inference only)
& 60.9 & 61.4 & 59.7 & 51.0 & 58.5 \\

F1-Score (both)
& 60.9 & 61.8 & 61.0 & 52.1 & 61.7 \\

\bottomrule
\end{tabular}%
}
\end{table}

Furthermore, in Table \ref{tab:perturbation_robustness}, we evaluate brightness \& contrast (illumination), snow (seasonal variation), and crop \& resize (viewpoint change). The results show that head selection remains consistent across all perturbations except snow—yielding the same top-3 heads—with Gaussian noise achieving the best performance. Overall, the results suggest that perturbation during head filtering helps identify a consistent set of change-informative heads, while its effect during inference is generally modest.

Lastly, we provide a fine-grained analysis of prompting, baseline subtraction, and perturbations in Table \ref{tab:baseline_perturbation2}. Following the original protocol, we use InternVL3-14B and select the Top-3 heads using the VL-CMU-CD training set. As shown in the tables below, the context-aware prompt has the largest effect on performance,  whereas the choice of baseline perturbation or subtraction leads to relatively modest variations. These results suggest that baseline perturbation or subtraction serves as an auxiliary step for refining attention signals passing through change-informative heads, while the semantic definition of changes in the input prompt plays a more essential role.

\clearpage


\begin{table}[t]
\centering

\setlength{\aboverulesep}{0.5pt}
\setlength{\belowrulesep}{0.5pt}
\setlength{\tabcolsep}{0.8mm}
\setlength{\belowcaptionskip}{1.0mm}

\caption{\textbf{Effect of baseline perturbations and baseline subtraction under generic and
context-aware prompts on InternVL3-14B.}}
\label{tab:baseline_perturbation2}

\begin{minipage}[t]{0.49\linewidth}
\centering
\resizebox{\linewidth}{!}{%
\begin{tabular}{lcc}
\toprule
\textbf{Perturbation}
& \textbf{w/o subtraction}
& \textbf{w/ subtraction} \\
\midrule

None                  & 23.5 & 24.5 \\
Gaussian noise        & 23.5 & 25.5 \\
Brightness \& contrast & 23.5 & 24.6 \\
Snow                  & 23.5 & 25.4 \\
Crop \& resize        & 23.5 & 24.7 \\

\bottomrule
\end{tabular}%
}

\vspace{0.5mm}
(a) Generic prompt
\end{minipage}%
\hfill
\begin{minipage}[t]{0.49\linewidth}
\centering
\resizebox{\linewidth}{!}{%
\begin{tabular}{lcc}
\toprule
\textbf{Perturbation}
& \textbf{w/o subtraction}
& \textbf{w/ subtraction} \\
\midrule

None                   & 56.6 & 60.8 \\
Gaussian noise         & 56.6 & 61.8 \\
Brightness \& contrast & 56.6 & 61.0 \\
Snow                   & 56.6 & 59.1 \\
Crop \& resize         & 56.6 & 61.7 \\

\bottomrule
\end{tabular}%
}

\vspace{0.5mm}
(b) Context-aware prompt
\end{minipage}

\end{table}

\subsection{Robustness to Viewpoint Variation}
\label{sup:d7}

\begin{wraptable}{r}{0.55\textwidth}
\vspace{-0.4cm}

\setlength{\aboverulesep}{0.5pt}
\setlength{\belowrulesep}{0.5pt}
\setlength{\tabcolsep}{0.8mm}
\setlength{\belowcaptionskip}{1.0mm}
\centering


\caption{\textbf{Performance under varying viewpoints}. We use the same experimental settings as those in Tables~\ref{tab1} and~\ref{tab2}.}
\label{tab12}
\vspace{-0.25cm}

\resizebox{\linewidth}{!}{%
\begin{tabular}{
    >{\raggedright\arraybackslash}p{3.2cm}
    >{\centering\arraybackslash}p{1.2cm}
    >{\centering\arraybackslash}p{1.2cm}
    >{\centering\arraybackslash}p{1.2cm}
    >{\centering\arraybackslash}p{1.2cm}
}
\toprule

\textbf{Methods} & \textbf{Aligned} & \textbf{Diff-1} & \textbf{Diff-2} & \textbf{Avg.} \\
\midrule
\rowcolor{gray!15}
\multicolumn{5}{c}{\textit{PSCD dataset}} \\
GeSCF & 36.3 & 11.1 & 5.7 & 17.7 \\
RSCD & \textcolor{blue}{45.9} & 34.1 & 23.5 & 34.5 \\
\rowcolor{violet!10} Ours (InternVL3-14B) & 45.2 & \textcolor{blue}{36.7} & \textcolor{blue}{26.9} & \textcolor{blue}{36.3} \\
\midrule
\rowcolor{gray!15}
\multicolumn{5}{c}{\textit{ChangeVPR dataset}} \\

GeSCF & 48.7 & 40.3 & 26.4 & 38.5 \\
RSCD & 50.7 & 37.7 & 27.1 & 38.5 \\
\rowcolor{violet!10} Ours (InternVL3-14B) & \textcolor{blue}{55.3} & \textcolor{blue}{44.8} & \textcolor{blue}{34.6} & \textcolor{blue}{44.9} \\

\bottomrule
\end{tabular}%
}
\end{wraptable}

To further evaluate the generalizability of our framework, we conduct experiments on the PSCD test split \citep{Sakurada2018WeaklySS} and ChangeVPR with varying viewpoints, following the evaluation protocol of RSCD \citep{Lin2024RobustSC} (see Table~\ref{tab12}). In addition to the standard setting, this protocol introduces controlled spatial offsets to the query
image---yielding the Diff-1 and Diff-2 variants with progressively larger viewpoint discrepancies. Across all unaligned settings, our InternVL3-14B \citep{Zhu2025InternVL3EA} consistently outperforms the competing methods. Notably, it maintains strong performance under both Diff-1 and the more challenging Diff-2 conditions, despite using neither an explicit viewpoint-alignment module nor a task-specific correspondence mechanism. This result shows that LVLMs can use their innate spatial understanding to distinguish meaningful changes from appearance discrepancies induced by viewpoint variation---enabling robust change localization under imperfect cross-view alignment.

\begin{table*}[h]
\renewcommand{\arraystretch}{1.0}
\setlength{\aboverulesep}{0.5pt}
\setlength{\belowrulesep}{0.5pt}
\setlength{\tabcolsep}{0.8mm}
\setlength{\belowcaptionskip}{1.0mm}
\footnotesize
\centering

\caption{\textbf{Further quantitative results of prior captioning-model-based methods and LVLM-based methods.}}
\label{further:quan}

\vspace{-6pt}

\begin{tabular}{@{}
  >{\raggedright\arraybackslash}p{0.27\textwidth}
  *{5}{>{\centering\arraybackslash}p{\dimexpr0.145\textwidth-2\tabcolsep\relax}}
@{}}
\toprule
\textbf{Methods}
& \textbf{SF-XL}
& \textbf{St Lucia}
& \textbf{Nordland}
& \textbf{MVTecAD}
& \textbf{Brain AD}  \\
\midrule

TAB & 17.1 & 21.7 & 16.2 & 14.0 & 19.8 \\
\hdashline
AnomalyGPT & 52.4 & 55.1 & 25.8 & \textcolor{blue}{57.7} & 53.0 \\
JUDO & 11.1 & 20.1 & 6.6 & 32.0 & 35.4 \\

\rowcolor{violet!10}
Ours (InternVL3-14B) & \textcolor{blue}{69.7}
                & \textcolor{blue}{71.7}
                & \textcolor{blue}{48.4}
                & 40.8 & \textcolor{blue}{78.3}  \\

\bottomrule
\end{tabular}

\vspace{-5pt}
\end{table*}

\subsection{Further Quantitative Results}
\label{sup:fur_quan}

We illustrate additional quantitative results using alternative localization methods. Specifically, we compare our approach with a localization model based on conventional change captioning methods, TAB---which is trained on the Spot-the-Diff dataset \citep{Jhamtani2018LearningTD}---as well as LVLM-based anomaly localization models---including AnomalyGPT and JUDO \citep{Gu2023AnomalyGPTDI, Kang2026JUDOAJ}. To ensure a fair comparison, we evaluate AnomalyGPT and JUDO in the 1-shot setting (paired-image). Because JUDO predicts anomalous grid cells rather than pixel-level masks, we convert its predicted cells to a bounding box and leverage SAM to obtain a final change mask. As described in Table \ref{further:quan}, the TAB model exhibits limited localization performance, suggesting that training on a small-scale change captioning dataset may not generalize to diverse change-centric domains. Moreover, anomaly-specialized LVLM (AnomalyGPT)---similar to GeSCF---transfers less effectively to other domains despite strong performance on industrial anomaly imagery. These results demonstrate the generality of our framework; by explicitly extracting spatial understanding from a frozen, general-purpose LVLM, our method achieves robust localization performance across both natural scenes and anomaly images without domain-specific training.

\subsection{Qualitative Results}
\label{sup:d6}
\begin{figure}[!t]
    \centering
    \vspace{-0.4cm}
    \includegraphics[width=0.92\textwidth]{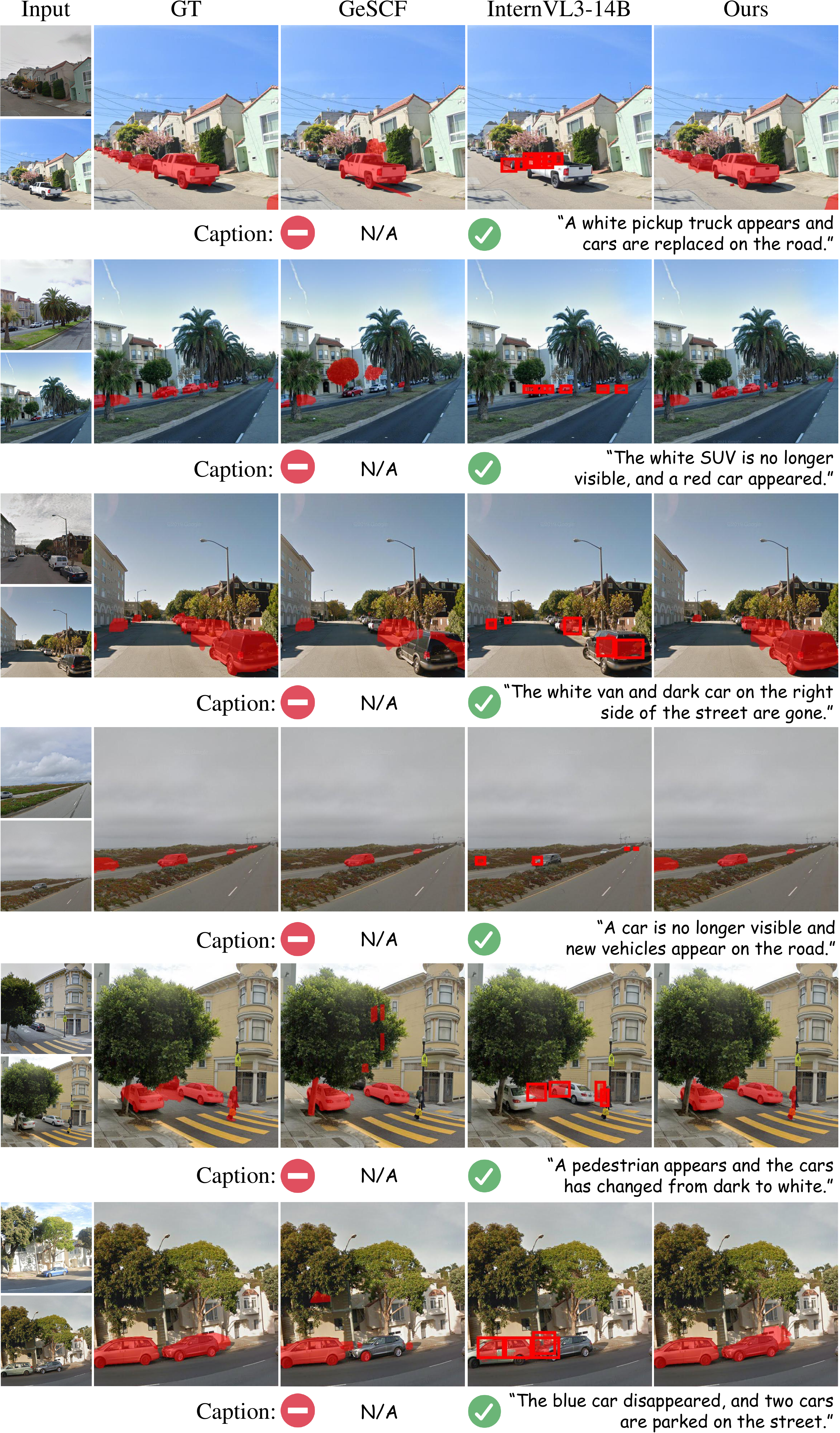}
    \caption{\textbf{Qualitative results on ChangeVPR SF-XL split}. Our method (InternVL3-14B-based) produces accurate change masks while concurrently describing the change in natural language.}
    \label{sup:qual_sfxl}
    \vspace{-0.4cm}
\end{figure}

\begin{figure}[!t]
    \centering
    \vspace{-0.4cm}
    \includegraphics[width=0.92\textwidth]{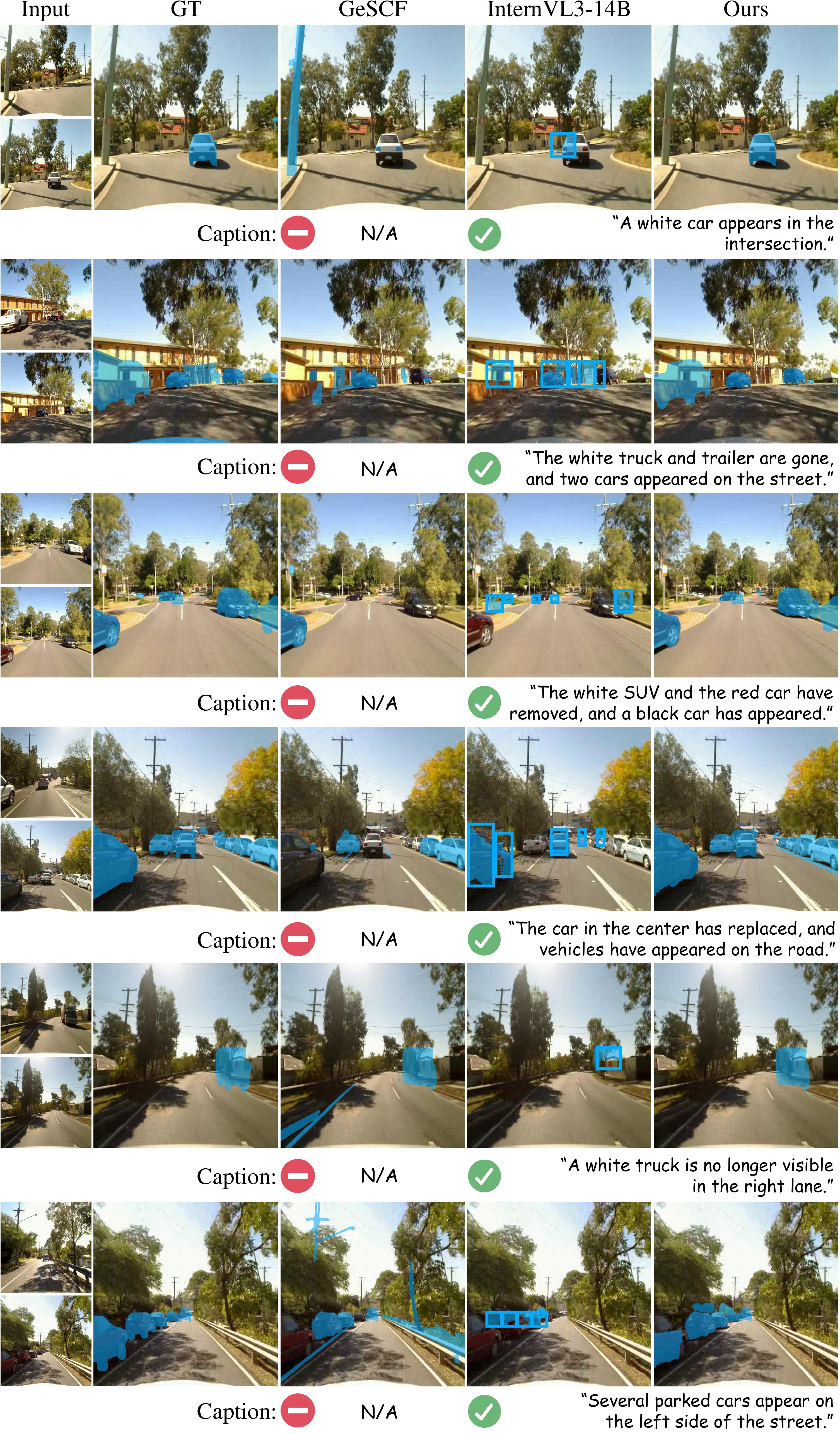}
    \caption{\textbf{Qualitative results on ChangeVPR St Lucia split}. Our method (InternVL3-14B-based) produces accurate change masks while concurrently describing the change in natural language.}
    \label{sup:qual_lucia}
    \vspace{-0.4cm}
\end{figure}

\begin{figure}[!t]
    \centering
    \vspace{-0.4cm}
    \includegraphics[width=0.92\textwidth]{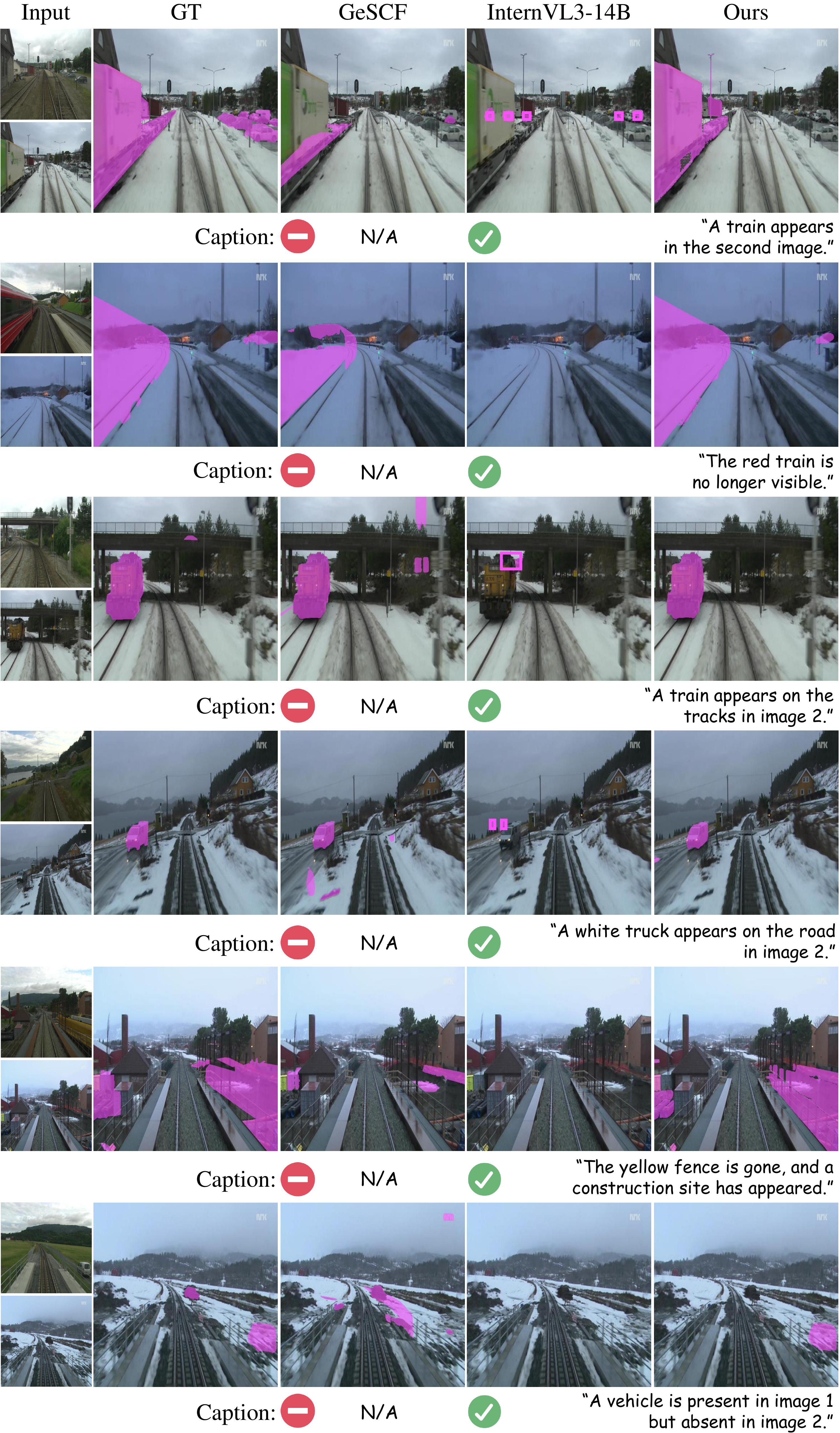}
    \caption{\textbf{Qualitative results on ChangeVPR Nordland split}. Our method (InternVL3-14B-based) produces accurate change masks while concurrently describing the change in natural language.}
    \label{sup:qual_nordland}
    \vspace{-0.4cm}
\end{figure}

\begin{figure}[!t]
    \centering
    \vspace{-0.4cm}
    \includegraphics[width=0.92\textwidth]{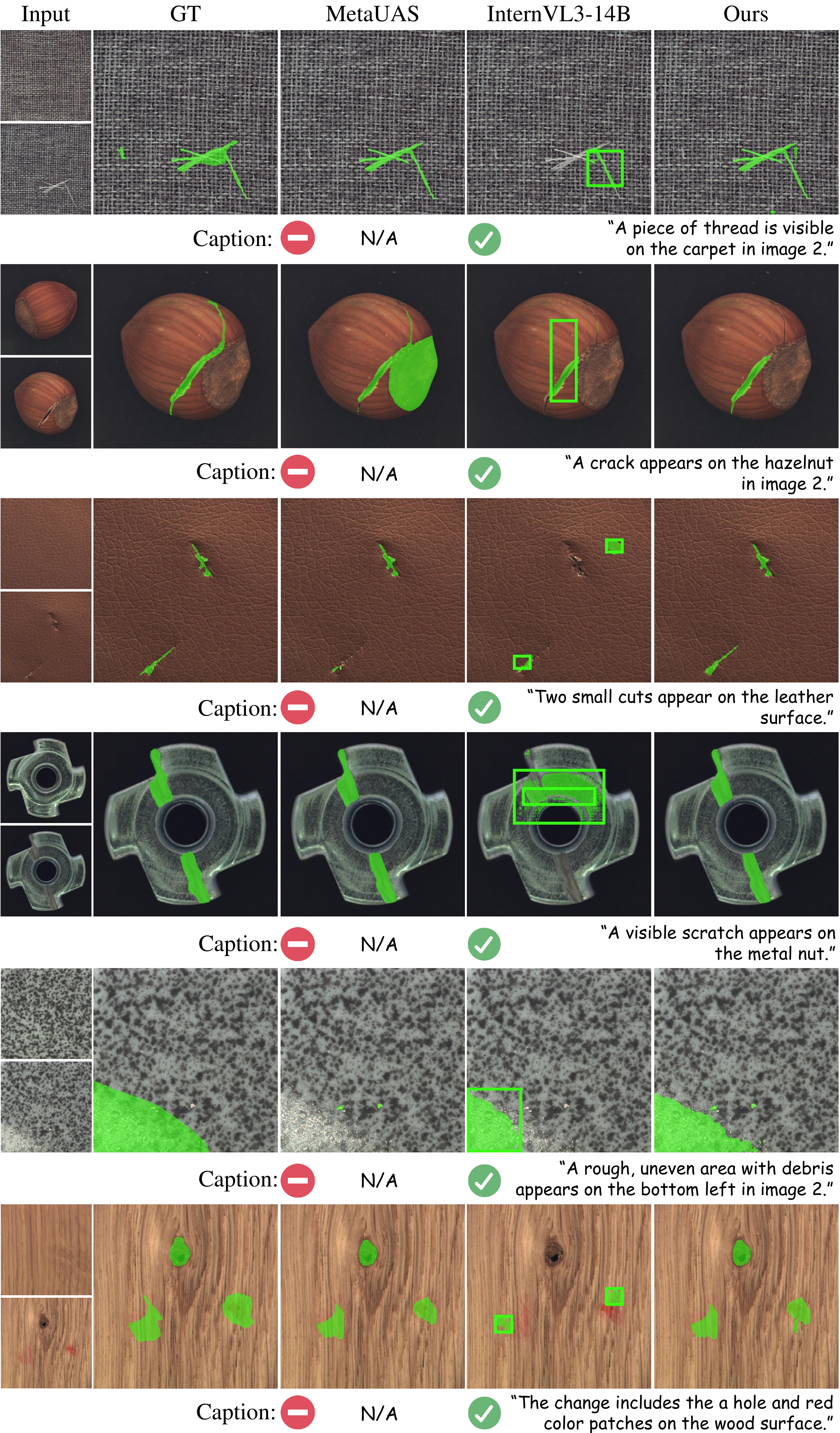}
    \caption{\textbf{Qualitative results on MVTecAD}. Our method (InternVL3-14B-based) produces accurate change masks while concurrently describing the change in natural language.}
    \label{sup:qual_mvtec}
    \vspace{-0.4cm}
\end{figure}

\begin{figure}[!t]
    \centering
    \vspace{-0.4cm}
    \includegraphics[width=0.92\textwidth]{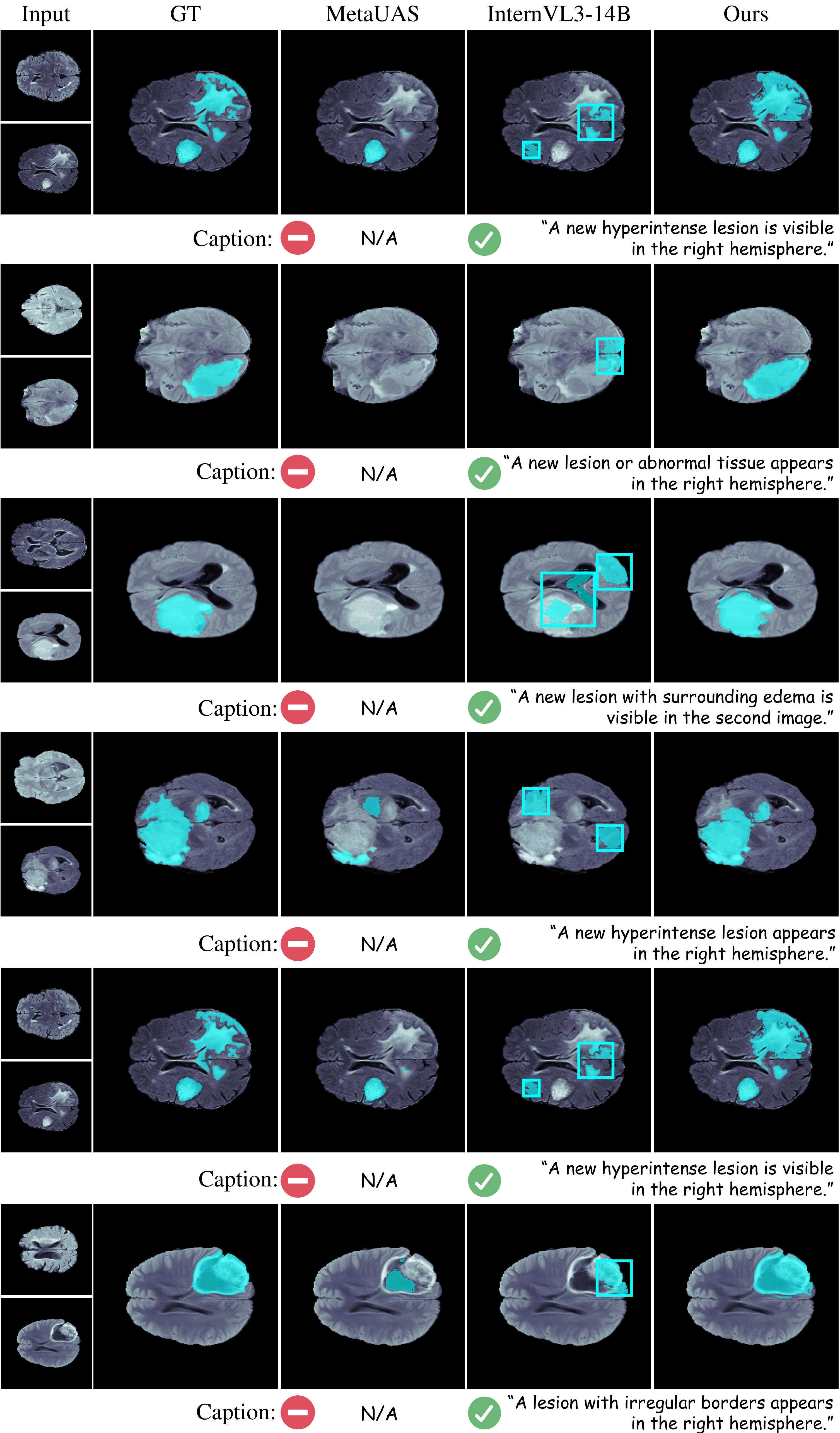}
    \caption{\textbf{Qualitative results on Brain AD}. Our method (InternVL3-14B-based) produces accurate change masks while concurrently describing the change in natural language.}
    \label{sup:qual_brain}
    \vspace{-0.4cm}
\end{figure}

In Figures~\ref{sup:qual_sfxl}--\ref{sup:qual_brain}, we present qualitative results that demonstrate the effectiveness of our framework relative to prior localization-only methods and LVLM-based baselines. Unlike previous localization-only approaches, our LVLM-based method \textit{concurrently} localizes changes and generates descriptive captions that characterize their semantic content. Moreover, whereas prior methods typically require domain-specific models or task-specific retraining, our framework can be adapted to diverse change-centric tasks through prompt design alone. Finally, in contrast to existing LVLM-based baselines that can \textit{say} change without reliably grounding it, our framework couples change reasoning with reliable localization---enabling it not only to \emph{say} what has changed, but also to \emph{see} where that change occurs.

\newpage

\section{Further Related Work}
\label{sup:e}


Visual change understanding research broadly spans three domains with distinct data characteristics: natural scenes, anomaly imagery, and satellite imagery. These domains have been studied independently due to their heterogeneous visual properties, acquisition conditions, and change patterns \citep{Lee2024SemiSupervisedSC}. In this study, we focus on natural scenes and anomaly domains, and formulate them within a unified framework by using LVLMs’ world knowledge and implicit spatial understanding.

Change understanding in natural scenes and anomaly imagery can both be formulated as identifying meaningful differences between a reference and an observed state. In natural scenes, these differences reflect temporal changes at the same location, including object motion, appearance or disappearance, and structural alterations \citep{Chen2021DRTANetDR,Wang2022HowTR,Lin2024RobustSC,Kim2024TowardsGS}. As discussed in the main paper, localization and captioning have largely evolved as separate research directions, likely in part because they require fundamentally different forms of supervision: dense pixel-level masks for localization and paired textual descriptions for captioning. Recent studies have sought to bridge this gap by adding a learnable layer on traditional change captioning models to aggregate localization cues \citep{Rahmanzadehgervi2024TABTA}. However, these approaches rely on small-scale, narrowly scoped benchmarks \citep{Jhamtani2018LearningTD, Park2019RobustCC}---leaving their applicability to diverse real-world changes unclear. In contrast, we investigate the attention representations of emerging LVLMs and demonstrate that their latent spatial understanding can be directly amplified into reliable change localization.

In anomaly imagery, the objective is to identify deviations from normal appearance, such as industrial defects or medical abnormalities \citep{Chen2023CLIPADAL,Zhou2023AnomalyCLIPOP,Cao2024AdaCLIPAC,Gao2025MetaUASUA}. Recent studies have increasingly connected LVLM-based anomaly understanding with spatial localization. AnomalyGPT learns a visual decoder and prompt embeddings from synthetic defects to localize industrial anomalies \citep{Gu2023AnomalyGPTDI}. Triad combines expert-proposed regions of interest with manufacturing-aware instruction tuning for industrial defect recognition and explanation \citep{Li2025TriadEL}. AG-VAS learns semantic anchor tokens and a mask decoder for anomaly segmentation across industrial and medical imagery \citep{Qu2026AGVASAZ}, while JUDO compares inspected images with normal references and uses supervised fine-tuning and reinforcement learning for industrial anomaly reasoning \citep{Kang2026JUDOAJ}. Lastly, MEDIC-AD learns anomaly-aware and inter-image difference tokens for medical symptom tracking, then trains a mask-supervised heatmap decoder for lesion localization \citep{Park2026MEDICADTM}. Although their architectures and target settings differ, these methods train anomaly-specific components or update model parameters using anomaly imagery data. In contrast, we draw on the latent understanding of a frozen LVLM to localize changes without task-specific training---applying the unified approach to both natural scenes and anomaly imagery.

Change understanding in remote sensing identifies surface changes over time using data captured by satellite or aerial platforms---offering a high-altitude perspective of phenomena such as urbanization, deforestation, and disaster damage \citep{Chen2022SARASNetSA,Bandara2022RevisitingCR,Bergamasco2022UnsupervisedCD,Noh2022UnsupervisedCD, Bernhard2023MapFormerBC, Hao2023SemisupervisedLP}. Although remote sensing change localization and captioning have likewise largely evolved as independent tasks, recent studies increasingly aim to unify both modalities. For example, Change3D formulates both tasks through video modeling with task-specific decoders \citep{Zhu2025Change3DRC}, while Change-Agent leverages a shared visual backbone with separate detection and captioning branches \citep{Liu2024ChangeAgentTI}. Moreover, several works support diverse change-analysis tasks through multimodal instruction tuning \citep{Kuckreja2023GeoChatGroundedLV, Irvin2024TEOChatAL, Wang2025XLRSBenchCY, Shu2026TerraScopePV}. In contrast, our framework offers a fundamentally different form of integration: it extracts and spatially amplifies change-informative latent attention signals within a frozen LVLM---enabling human-like change understanding through the concurrent process of \textit{seeing} and \textit{saying}. Importantly, this is achieved without task-specific branches or parameter updates---preserving the model’s original general-purpose capabilities.


\clearpage

\begin{table}[!t]
    \centering
    \renewcommand{\arraystretch}{1.0}
    \setlength{\aboverulesep}{1pt}
    \setlength{\belowrulesep}{1pt}
    \setlength{\tabcolsep}{0.8mm}
    \setlength{\belowcaptionskip}{1.0mm}

    \begin{minipage}[t]{0.4\textwidth}
        \vspace{0pt}
        \centering

        \caption{\textbf{Rank of final top-3 heads.}}
        \label{tab:pscd_left}
        \vspace{-0.2cm}
        \resizebox{0.97\linewidth}{!}{%
            \begin{tabular}{
                >{\raggedright\arraybackslash}p{2.4cm}
                >{\centering\arraybackslash}p{1.4cm}
                >{\centering\arraybackslash}p{1.4cm}
                >{\centering\arraybackslash}p{1.4cm}
            }
                \toprule
                \textbf{Methods}
                & \textbf{L37 H34}
                & \textbf{L38 H38}
                & \textbf{L38 H35} \\
                \midrule
                PT
                & 2 & 10 & 12 \\
                \rowcolor{gray!10} \:+ SFT
                & 1
                & 3 & 2 \\
                \rowcolor{gray!10} \:+ SFT \& MPO
                & 1
                & 2
                & 3
                \\
                \bottomrule
            \end{tabular}%
        }
    \end{minipage}%
    \begin{minipage}[t]{0.59\textwidth}
        \vspace{0pt}
        \centering

        \caption{\textbf{Performance across training pipelines.}}
        \label{tab:pscd_right}
        \vspace{-0.2cm}
        
        \resizebox{0.97\linewidth}{!}{%
            \begin{tabular}{
                >{\raggedright\arraybackslash}p{2.2cm}
                >{\centering\arraybackslash}p{1.2cm}
                >{\centering\arraybackslash}p{1.4cm}
                >{\centering\arraybackslash}p{1.5cm}
                >{\centering\arraybackslash}p{1.7cm}
                >{\centering\arraybackslash}p{1.7cm}
            }
                \toprule
                \textbf{Methods}
                & \textbf{SF-XL}
                & \textbf{St Lucia}
                & \textbf{Nordland}
                & \textbf{MVTecAD}
                & \textbf{Brain AD} \\
                \midrule
                PT
                & 54.8
                & 68.1 & 30.2 & 33.9 & 58.0 \\
                \rowcolor{gray!10} \:+ SFT
                & 69.4
                & 69.8 & 47.5 & 38.3 & 75.8 \\
                \rowcolor{violet!10}
                \rowcolor{gray!10} \:+ SFT \& MPO
                & \textcolor{blue}{69.7}
                & \textcolor{blue}{71.7}
                & \textcolor{blue}{48.4}
                & \textcolor{blue}{40.8} & \textcolor{blue}{78.3} \\
                \bottomrule
            \end{tabular}%
        }
    \end{minipage}
\end{table}

\section{Where Do Change-Informative Heads Originate From?}
\label{sup:f}

To investigate the question---``\textit{where do change-informative heads originate from?}''---we apply our approach to InternVL3-14B checkpoints obtained at successive stages of its training pipeline, where training proceeds sequentially from native multimodal pretraining (PT), to supervised fine-tuning (SFT), and finally to reinforcement learning \citep{Wang2024EnhancingTR} (MPO). As illustrated in Table~\ref{tab:pscd_left}, the head ranked first in the final model is already ranked second after PT---indicating that part of the eventual change-sensitive circuitry emerges during pretraining. In contrast, the other two final top-ranked heads initially appear at modest ranks of tenth and twelfth. Following SFT, however, all three heads rise to the top three positions, and their membership is maintained after MPO, with only a slight change in ordering. This observation suggests that PT sets an initial, partially change-relevant representation, whereas SFT amplifies a small set of heads into the dominant change-informative circuitry. This finding is consistent with the performance trends in Table~\ref{tab:pscd_right}: SFT yields significant localization improvements across all five benchmarks, while MPO delivers smaller but consistent additional gains. Together, these results suggest that supervised multimodal alignment is the primary stage at which change-relevant attention becomes reliably localized, whereas reinforcement learning further calibrates this capability.

Moreover, to further investigate the origins of change-informative
knowledge, we conduct three additional experiments using
LLaVA-OneVision-7B. We select this model because its training recipe and
data are publicly available, enabling a controlled analysis of its
training data. In addition, its training proceeds through successive
single-image and multi-image instruction-tuning stages, allowing us to
examine how each stage shapes change-informative knowledge. Specifically,
we investigate the effects of model scale, training stages, and
change-centric training data.

\textbf{Model Scale.}
We compare LLaVA-OneVision-7B with its 0.5B and 72B to examine how \textit{large} a large vision-language model needs to be to inherit change-informative knowledge. As shown in Table~\ref{tab:origin_scale}, the 7B model consistently outperforms
the 0.5B model across all benchmarks. This suggests that a sufficiently
large model may be needed to make change-informative spatial cues
accessible through attention heads. However, gains tend to saturate at
larger scales for several domains.

\begin{table}[t]
\centering

\setlength{\aboverulesep}{0.5pt}
\setlength{\belowrulesep}{0.5pt}
\setlength{\tabcolsep}{0.8mm}
\setlength{\belowcaptionskip}{1.0mm}

\caption{\textbf{Effect of model scale on change localization using
LLaVA-OneVision.}}
\label{tab:origin_scale}
\vspace{-0.2cm}

\resizebox{0.65\columnwidth}{!}{%
\begin{tabular}{lccccc}
\toprule
\textbf{Scale}
& \textbf{SF-XL}
& \textbf{St Lucia}
& \textbf{Nordland}
& \textbf{MVTecAD}
& \textbf{Brain AD} \\
\midrule

LLaVA-OneVision-0.5B & 17.2 & 16.8 & 4.4 & 12.5 & 40.6 \\
LLaVA-OneVision-7B   & 63.5 & 65.9 & \textcolor{blue}{43.2} & 35.7 & \textcolor{blue}{68.0} \\
LLaVA-OneVision-72B  & \textcolor{blue}{67.4} & \textcolor{blue}{71.1} & 37.8 & \textcolor{blue}{40.4} & 67.5 \\

\bottomrule
\end{tabular}%
}
\end{table}

\textbf{Training Stages.}
We also examine successive LLaVA-OneVision-7B checkpoints after pretraining,
single-image instruction tuning, and OneVision training with single-image
and multi-image/frame data. As described in Table~\ref{tab:origin_stages},
single-image SFT yields the largest gains in change localization on most
benchmarks, while subsequent OneVision training provides additional
improvements. This suggests that instruction
tuning plays a major role in making change-informative spatial cues
accessible, while multi-image training may further enhance their utility
by enabling the model to learn how to reason about relationships between images. Meanwhile, as shown in Table~\ref{tab:pscd_right}, InternVL3 already exhibits reasonable change localization
performance after pretraining.
One possible explanation is that its pretraining includes interleaved
image--text and video--text data, providing earlier exposure to multiple
images or frames that may contribute to the emergence of
change-informative heads.

\begin{table}[t]
\centering

\setlength{\aboverulesep}{0.5pt}
\setlength{\belowrulesep}{0.5pt}
\setlength{\tabcolsep}{0.8mm}
\setlength{\belowcaptionskip}{1.0mm}

\caption{\textbf{Effect of successive training stages on change
localization using LLaVA-OneVision-7B.}}
\label{tab:origin_stages}

\resizebox{0.7\columnwidth}{!}{%
\begin{tabular}{lccccc}
\toprule
\textbf{Training stage}
& \textbf{SF-XL}
& \textbf{St Lucia}
& \textbf{Nordland}
& \textbf{MVTecAD}
& \textbf{Brain AD} \\
\midrule

Single-image pretraining
& 12.4 & 5.4 & 7.5 & 8.9 & 41.5 \\

+ Single-image SFT
& 57.6 & 65.4 & 41.5 & 31.9 & 48.2 \\

+ OneVision training
& \textcolor{blue}{63.5} & \textcolor{blue}{65.9} & \textcolor{blue}{43.2}
& \textcolor{blue}{35.7} & \textcolor{blue}{68.0} \\

\bottomrule
\end{tabular}%
}
\end{table}

\textbf{Training data.}
We conduct a data ablation during OneVision training by excluding five
change-centric datasets: Spot-the-Diff, CLEVR-Change, HQ-Edit-Diff,
MagicBrush-Diff, and Birds-to-Words. These datasets contain 42.5K samples,
comprising approximately 2.7\% of the OneVision training data. We also
consider an ablation that removes a comparable amount of
non-change-centric data (42.6K samples). As shown in Table~\ref{tab:origin_data}, we successfully reproduce
performance comparable to that of the original LLaVA-OneVision-7B model. Notably, removing a comparable amount of random non-change-centric data led to a larger drop in localization performance than removing the five change-centric datasets. These results suggest that change-informative spatial knowledge may not depend solely on change-centric training data; more general multi-image reasoning data may also contribute to its emergence, even without task-specific change supervision.

\begin{table}[t]
\centering

\setlength{\aboverulesep}{0.5pt}
\setlength{\belowrulesep}{0.5pt}
\setlength{\tabcolsep}{0.8mm}
\setlength{\belowcaptionskip}{1.0mm}

\caption{\textbf{Effect of training data on change localization using
LLaVA-OneVision-7B.}}
\label{tab:origin_data}

\resizebox{0.9\columnwidth}{!}{%
\begin{tabular}{lccccc}
\toprule
\textbf{Setting}
& \textbf{SF-XL}
& \textbf{St Lucia}
& \textbf{Nordland}
& \textbf{MVTecAD}
& \textbf{Brain AD} \\
\midrule

Base
& 63.5 & 65.9 & 43.2 & \textcolor{blue}{35.7} & 68.0 \\

\midrule

Reproduced
& \textcolor{blue}{63.9} & \textcolor{blue}{66.8} & \textcolor{blue}{45.9}
& 35.0 & \textcolor{blue}{68.8} \\

Reproduced w/o 5 change-centric datasets
& 62.2 & 65.6 & 42.8 & 35.2 & 66.5 \\

Reproduced w/o 5 non-change-centric datasets
& 60.3 & 64.7 & 41.1 & 34.8 & 67.5 \\

\bottomrule
\end{tabular}%
}
\end{table}

\begin{table}[H]
\centering

\setlength{\aboverulesep}{0.5pt}
\setlength{\belowrulesep}{0.5pt}
\setlength{\tabcolsep}{0.8mm}
\setlength{\belowcaptionskip}{1.0mm}

\caption{\textbf{Effect of SAM-based refinement, categorized into improved, worsened, and unchanged cases.}}
\label{tab:improved_worsened}

\resizebox{0.6\columnwidth}{!}{%
\begin{tabular}{lccc}
\toprule
\textbf{Dataset}
& \textbf{Improved}
& \textbf{Worsened}
& \textbf{Unchanged} \\
\midrule

ChangeVPR (natural)
& 91.4\% & 8.4\% & 0.2\% \\

MVTecAD (industrial)
& 68.5\% & 28.8\% & 2.8\% \\

\bottomrule
\end{tabular}%
}
\end{table}

\section{Limitations}
\label{sup:g}

First, while the proposed criteria effectively excavate change-informative heads, applying criteria~1 and~2 generally requires paired images. Extending the framework to video-based settings \citep{Yoon2026VSCDVS} or single-image anomaly detection \citep{Hou2026VisualADLZ}---where change must be inferred without an explicit reference image---is an important direction for future work. 
Second, as shown in Appendix \ref{sup:d7}, handling large viewpoint changes remains an ongoing challenge for all change localization models, as their performance declines with increasing perturbation severity. Third, while SAM generally improves localization performance---as validated in Table \ref{tab:sad} and Figure \ref{fig:sad_fig}---Table \ref{tab:improved_worsened} shows SAM often results in lower localization scores for 28.8\% of samples on MVTecAD (industrial image), compared with 8.4\% of natural-image samples—indicating that the extent of its benefits may vary across domains.
Lastly, although our method is the first to demonstrate strong performance across both natural scenes and anomaly imagery, its performance is comparatively less pronounced on remote sensing imagery. The possible reason is---in line with Section~\ref{sup:f}---likely limited exposure to remote sensing data during pretraining and supervised fine-tuning stages---as the training data largely consist of general-purpose visual question answering (VQA) data in the natural image domain \citep{Goyal2016MakingTV, Hudson2019GQAAN, Marino2019OKVQAAV} or medical domain \citep{Lau2018DescriptorA, Liu2021SlakeAS, Zhang2024DevelopmentOA}. This limitation reflects a broader challenge in current LVLMs rather than a constraint specific to our framework. As future foundation models are trained on more balanced and visually diverse data, we expect our training-free framework to extend naturally to a broader range of visual domains.

\end{document}